\documentclass[conference]{IEEEtran}
\IEEEoverridecommandlockouts
\usepackage{cite}
\usepackage{amsmath,amssymb,amsfonts}
\usepackage{algorithm}
\usepackage{algorithmic}
\usepackage{graphicx}
\usepackage{textcomp}
\usepackage{xcolor}
\usepackage{booktabs}
\usepackage{multirow}
\usepackage{tikz}
\usetikzlibrary{arrows.meta,positioning,fit,calc}
\usepackage[hidelinks]{hyperref}
\usepackage{microtype}

\newcommand{\Top}{\operatorname{Top}}

\begin{document}

\title{ Dynamic Feedback-Guided Anomaly Detection under Adaptive Threats}

%\author{\IEEEauthorblockN{Anonymous Author(s)}
%\IEEEauthorblockA{\textit{Paper under double-blind review}}}
\author{
\IEEEauthorblockN{Ahamed Foisal\IEEEauthorrefmark{1},
Mohamad Altrabulsi\IEEEauthorrefmark{1},
Asif Tauhid\IEEEauthorrefmark{1},\\
Sidahmed Benabderrahmane\IEEEauthorrefmark{1},
Petko Valtchev\IEEEauthorrefmark{7},
and Talal Rahwan\IEEEauthorrefmark{1}}
\IEEEauthorblockA{\IEEEauthorrefmark{1}\textit{New York University NYUAD, Computer Science}\\
ahamedfoisal@nyu.edu, mka7870@nyu.edu, asif.tauhid@nyu.edu,\\
sidahmed.benabderrahmane@nyu.edu, talal.rahwan@nyu.edu\\
\IEEEauthorrefmark{7}\textit{UQAM University of Quebec in Montreal, Computer Science}\\
valtchev.petko@uqam.ca}
}
\maketitle

\begin{abstract}
Rare attacks hide among large volumes of benign activity, and analysts can inspect only a short queue of alerts. Adaptive attacker--defender loops are a natural way to stress-test anomaly rankers in this setting, but a rising detection curve may reflect a stronger defender, a weaker generator, or feedback that was never inspected. We formulate an oracle-mediated Red Queen loop: an oracle mixes generated anomalies into benign batches and reveals labels only for the defender's top-$k$ records. The generator never sees labels; it receives a compressed summary of missed positives and a surrogate of the defender's post-feedback scores, which reflect confirmed labels only indirectly. The defender learns ensemble weights over fixed detectors and reranks by similarity to confirmed threats. Across eleven provenance, network and tabular datasets, three generators and five seeds, we run 2{,}805 matched runs in three studies: frozen-component controls, single-detector and ablation conditions, and a held-out evaluation on real anomalies the loop never sees. Generator adaptation evades fixed defenders, lowering inspection recall in 19 of 33 settings. Ensemble-weight learning never reduces recall: it improves it in 11 settings on identical payloads and in 21 against adaptive generators. Similarity reranking helps modestly, and the ensemble is outperformed by its own autoencoder in 20 settings. On held-out real anomalies the full loop improves ranking on three datasets (AUC 0.65 to 0.86 on aPascal, 0.73 to 0.87 on CICIoMT2024), has no clear effect on six, is mixed on CelebA-bald, and hurts on Covertype, whose real attacks duplicate benign records. Transfer from simulated to real attacks is therefore dataset-dependent.
\end{abstract}


\section{Introduction}

Advanced persistent threats (APTs) are designed to resemble ordinary administrative and user activity and to persist over long periods~\cite{alshamrani2019apt}. In system-level provenance data, the malicious processes of an APT campaign are a vanishing fraction of the population: the DARPA Transparent Computing (TC) Engagement~3 Clearscope process view contains 13 malicious processes among 12{,}106~\cite{berrada2020baseline}. Supervised learning is impractical at this rarity, so unsupervised detectors fitted to benign behavior are the common starting point~\cite{chandola2009anomaly,pang2021deep,berrada2020baseline}. Two operational facts complicate their evaluation. First, analysts read a ranked queue and can inspect only its head, so the relevant quantity is how many true threats appear in the first $k$ alerts rather than global separability~\cite{campos2016evaluation}. Second, attackers adapt: once a detector is deployed, the behaviors it ranks as normal become the attacker's target. This continual pressure is often described with the Red Queen metaphor, after the evolutionary hypothesis that competing species must keep adapting merely to retain their relative fitness~\cite{vanvalen1973}.

A natural response is to simulate the arms race: let a generator synthesize anomalies that try to evade a detector, let the detector learn from limited feedback, and iterate. Such loops are attractive both as stress tests and as a way to harden detectors without waiting for real attacks. They are also easy to misinterpret. A defender's detection rate can rise because the defender improved, because the generator drifted into easily detected regions, or because the metric counts records that were promoted by feedback but never inspected. And even a defender that genuinely improves against generated attacks may not improve against real ones. Without controls that freeze each adaptive component separately, and without real anomalies held out from the loop, a rising curve identifies neither its cause nor its value.

This paper makes the loop's information channels explicit and measures what each component contributes, across eleven datasets from three domains. An \emph{oracle} holds the labels and mimics a finite analyst budget. Each round it mixes generated anomalies into a benign batch, reveals labels only for the defender's top-$k$ records, and gives the generator a compressed summary of the positives that escaped inspection. The defender combines fixed benign-trained detectors through ensemble weights learned from the revealed pairs, then reranks the batch by similarity to confirmed threats. Generators adapt against a differentiable surrogate fitted to the defender's post-feedback scores; the generator never sees labels, but those scores reflect confirmed labels indirectly (Section~\ref{sec:formulation}).

We ask four questions. \emph{RQ1:} does generator adaptation increase evasion? \emph{RQ2:} does ensemble-weight learning from budgeted labels help the defender? \emph{RQ3:} does similarity reranking help? \emph{RQ4:} do gains against generated attacks transfer to real anomalies that the loop never sees? Study~1 (matched controls) answers RQ1--RQ3, Study~2 (single detectors and ablations) qualifies them, and Study~3 (held-out real anomalies) answers RQ4.

\textbf{Contributions.}
\begin{enumerate}
\item An oracle-mediated Red Queen formulation for budgeted anomaly ranking with explicit, asymmetric information channels, and an implementation with fixed base detectors, pairwise ensemble-weight learning, similarity reranking, and three generator strategies (Sections~\ref{sec:formulation}--\ref{sec:method}).
\item An evaluation protocol that separates \emph{inspection} outcomes (what the analyst actually confirmed) from \emph{post-feedback} ranking quality, compares inspected positives and negatives on a shared payload-level score scale, and adds a held-out population of real anomalies that never enters the loop (Section~\ref{sec:protocol}).
\item Three matched studies on eleven provenance, network and tabular datasets, 2{,}805 runs and 84{,}150 rounds in total, with frozen-component controls, single-detector and ablation conditions, shared random streams, payload-level validation, and paired seed-level uncertainty (Sections~\ref{sec:setup}--\ref{sec:results}).
\item Findings, including negative ones: generator adaptation evades fixed defenders; weight learning is the most reliable defense; similarity reranking helps modestly; the ensemble is outperformed by its own autoencoder; and gains against generated attacks transfer to real held-out anomalies on some datasets, not on others, and not when real attacks are indistinguishable from benign records (Sections~\ref{sec:results}--\ref{sec:discussion}).
\end{enumerate}

To check cross-machine reproducibility, we also ran the Study~1 design for three of the datasets (Clearscope, aPascal and AID362) on a second machine; Section~\ref{sec:repro} quantifies the agreement.

\section{Related Work}\label{sec:related}

\textbf{Provenance-based APT detection.} System provenance records causal interactions among processes, files, and network endpoints and is a standard substrate for APT detection. Berrada et al.\ established unsupervised baselines on DARPA TC process views using multiple contextual feature sets~\cite{berrada2020baseline}; StreamSpot~\cite{manzoor2016streamspot}, UNICORN~\cite{han2020unicorn}, and SLEUTH~\cite{hossain2017sleuth} address streaming graph anomaly detection, runtime provenance sketching, and attack reconstruction. RPG-AE~\cite{tauhid2026rpgae} combines a graph autoencoder~\cite{kipf2016vgae} over a $k$-nearest-neighbor process graph with Apriori-mined~\cite{agrawal1994apriori} rare co-occurrence patterns. Here the graph autoencoder is evaluated as a single-detector defender; the rare-pattern component is not included.

\textbf{Network intrusion and tabular outlier benchmarks.} KDD Cup~'99 and its analyses~\cite{tavallaee2009kdd} remain standard network-intrusion benchmarks despite known artifacts, and CICIoMT2024~\cite{dadkhah2024ciciomt} provides recent multi-protocol Internet-of-Medical-Things traffic. Categorical outlier-detection benchmarks~\cite{pang2016outlier,pires_categorical} derive rare classes from public datasets such as Covertype~\cite{blackard1999covertype} and CelebA~\cite{liu2015celeba}.

\textbf{Unsupervised and weakly supervised detection.} Isolation Forest~\cite{liu2008isolation}, one-class SVM~\cite{scholkopf2001ocsvm}, and reconstruction-based autoencoders~\cite{pang2021deep} are widely used benign-trained detectors; Deep Isolation Forest~\cite{xu2023dif} extends isolation to learned representations. When a few labels are available, semi-supervised objectives can exploit them~\cite{gornitz2013toward,ruff2020deepsad}, and outlier exposure trains against auxiliary anomalies~\cite{hendrycks2019oe}. Evaluation under extreme imbalance is sensitive to the chosen measure~\cite{campos2016evaluation}; we use budgeted recall, nDCG~\cite{jarvelin2002ndcg}, AUC and average precision.

\textbf{Feedback-guided anomaly discovery.} Active anomaly discovery uses analyst labels on top-ranked instances to reweight detector components or ensemble members~\cite{das2016incorporating,siddiqui2018feedback}. Our defender update belongs to this family: it learns ensemble weights from the oracle's top-$k$ labels using a pairwise logistic ranking loss~\cite{burges2005ranknet}. Unlike these works, the anomalies to be found are themselves adaptive, and the generator receives a deliberately degraded view of the outcome.

\textbf{Adversarial learning and games.} Adversarial classification models the attacker as a cost-sensitive opponent~\cite{dalvi2004adversarial}; Stackelberg formulations treat the learner as a leader and the attacker as a follower~\cite{bruckner2011stackelberg}; see~\cite{biggio2018wild} for a survey. Black-box attacks commonly train a substitute model to approximate the target~\cite{papernot2017practical}, which motivates our differentiable surrogate. We do not claim an equilibrium; we study a finite-horizon repeated interaction empirically.

\textbf{Generative models for anomalies.} GANs~\cite{goodfellow2014gan} and diffusion models~\cite{ho2020ddpm}, including discrete-state variants~\cite{austin2021d3pm}, are used for anomaly detection and for synthesizing tabular data~\cite{schlegl2017anogan,xu2019ctgan,liu2025diffusionad}. Our neural generators are deliberately lightweight versions of these families (Section~\ref{sec:attacker}); we therefore draw no conclusion about the relative merit of full GAN and diffusion architectures.

\section{Problem Formulation}\label{sec:formulation}

\begin{figure}[t]
\centering
\begin{tikzpicture}[
  box/.style={draw, rounded corners=2pt, align=center, font=\footnotesize, minimum height=0.85cm, inner sep=3pt},
  arr/.style={-{Stealth[length=2.2mm]}, thick},
  lab/.style={font=\scriptsize, align=center}]
\node[box, minimum width=2.3cm] (gen) {Generator $\mathcal{G}_\theta$\\(candidate / GAN-style /\\diffusion-style)};
\node[box, minimum width=2.3cm, right=1.25cm of gen] (orc) {Oracle $\mathcal{O}$\\labels, budget $k$};
\node[box, minimum width=2.3cm, below=1.35cm of orc] (def) {Defender $\mathcal{D}$\\fixed AE, IF, OC-SVM, RID\\+ learned weights $w$};
\node[box, minimum width=2.3cm, below=1.35cm of gen] (sur) {Surrogate $f_\psi$\\(score regressor)};
\node[box, fill=black!4, above=0.45cm of orc] (pool) {Benign pool};
\draw[arr] (pool) -- node[lab, right]{$B_t$} (orc);
\draw[arr] (gen) -- node[lab, above]{$A_t$} (orc);
\draw[arr] ([xshift=-4mm]orc.south) -- node[lab, left]{$X_t$} ([xshift=-4mm]def.north);
\draw[arr] ([xshift=4mm]def.north) -- node[lab, right]{ranking $\pi_t$} ([xshift=4mm]orc.south);
\draw[arr] (orc.north west) to[bend right=28] node[lab, above]{$q_{t+1}=\Gamma(M_t)$} (gen.north east);
\draw[arr] (orc.east) to[bend left=45] node[lab, right]{top-$k$\\labels $L_t$} (def.east);
\draw[arr] (def) -- node[lab, above]{$\hat s_t$} (sur);
\draw[arr] (sur) -- node[lab, left]{$\nabla$ evasion} (gen);
\end{tikzpicture}
\caption{Information flow in one round. The defender sees labels only for its initial top-$k$; the generator sees no labels, only a compressed summary of missed positives and a surrogate fitted to the defender's post-feedback scores, which reflect confirmed labels indirectly through the similarity bonus.}
\label{fig:loop}
\end{figure}
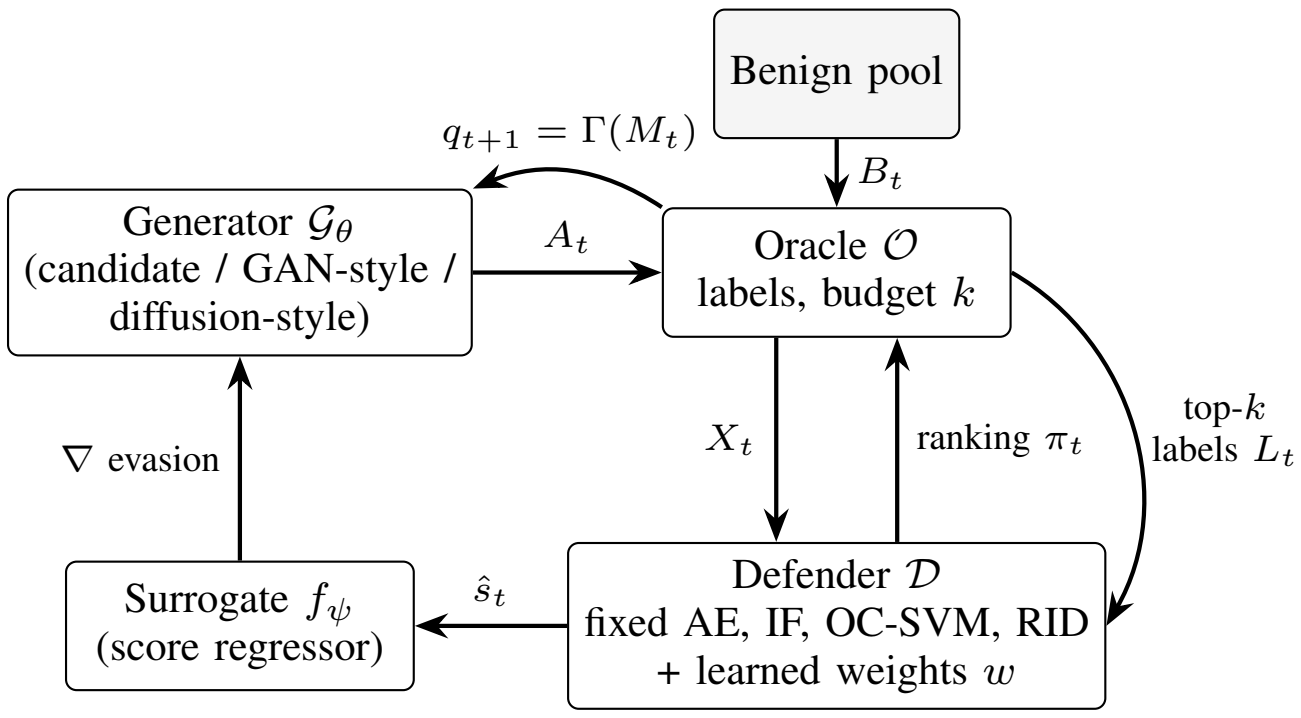

Let $\mathcal{X}=\{0,1\}^{D}$ be the space of binary process (or record) vectors and $y\in\{0,1\}$ a label, with $y=1$ denoting an anomaly. Labels are held only by an oracle $\mathcal{O}$. A defender $\mathcal{D}$ produces anomaly scores; a generator (attacker) $\mathcal{G}$ produces synthetic anomalies. Interaction proceeds over rounds $t=1,\dots,T$ (Fig.~\ref{fig:loop}):
\begin{enumerate}
\item The oracle samples a background batch $B_t$ of $b$ records from a benign pool.
\item The generator produces $a$ synthetic anomalies $A_t=\mathcal{G}_{\theta_t}(q_t, Z_t)$, conditioned on the current oracle summary $q_t$ and noise $Z_t$.
\item The oracle forms the payload $X_t=B_t\cup A_t$, where every $x\in A_t$ has $y=1$.
\item The defender scores every $x\in X_t$ with $s_t(x)$, inducing a ranking $\pi_t$.
\item The oracle releases asymmetric feedback (below).
\end{enumerate}

\textbf{Information asymmetry.} With an inspection budget $k\ll|X_t|$, the defender receives the exact labels of the initial top-$k$:
\begin{equation}
L_t=\{(x,y):x\in \Top_k(\pi_t)\}.
\end{equation}
The generator never receives labels directly. It receives a compressed summary of the positives that escaped inspection, $M_t=\{x\in X_t: y=1,\ x\notin\Top_k(\pi_t)\}$:
\begin{equation}
q_{t+1}=\Gamma(M_t),\qquad \Gamma_{\text{mean}}(M_t)=\frac{1}{|M_t|}\sum_{x\in M_t}x,
\end{equation}
with $q_{t+1}=q_t$ when $M_t$ is empty. Study~1 uses the mean; Study~2 (Section~\ref{sec:protocol}) also tests a representative row, the missed positive closest to the mean (``medoid'' for brevity), and a thresholded mask $\Gamma_{\text{mask}}(M_t)_j=\mathbb{1}[\Gamma_{\text{mean}}(M_t)_j\ge 0.5]$. The oracle makes exactly one label release per round; any later reranking of the same payload is not re-inspected.

\textbf{Indirect label information.} The generator also has black-box access to the defender through a surrogate fitted to the defender's \emph{post-feedback} scores (Section~\ref{sec:attacker}). Those scores include the similarity bonus~\eqref{eq:sim}, which is computed from the confirmed positives, so the surrogate indirectly reflects which records the oracle confirmed: records similar to confirmed attacks score higher. The channels are therefore asymmetric in resolution rather than leak-free: the defender sees exact labels for $k$ records, while the generator sees an aggregate of its missed samples and a smoothed, label-influenced score surface. In the no-similarity condition the surrogate is fitted to base scores, which depend on past labels only through the learned weights, so the similarity contrast of Study~1 also measures the effect of this indirect channel.

\textbf{Objectives.} The defender seeks to place true anomalies within the inspected head of the ranking; the generator seeks to place its samples beyond it while remaining statistically similar to real anomalies. Section~\ref{sec:protocol} defines the measurements used for both.

\section{Method}\label{sec:method}

\subsection{Defender}\label{sec:defender}

\textbf{Base detectors.} The defender combines $M=4$ detectors fitted once to the benign pool: (i) a fully connected autoencoder ($D\!\to\!128\!\to\!32\!\to\!128\!\to\!D$, ReLU) trained with binary cross-entropy, whose score is the per-record reconstruction cross-entropy; (ii) a standard Isolation Forest~\cite{liu2008isolation} (200 trees, up to 2{,}048 samples per tree) on robust-scaled features; (iii) an RBF one-class SVM~\cite{scholkopf2001ocsvm} ($\nu=0.05$) on the same scaling; and (iv) a single-feature rarity detector (RID) that scores a record by the mean of $-\log p_j$ over its active features, where $p_j$ is the Laplace-smoothed benign frequency of feature $j$. RID measures the rarity of individual features, not of feature co-occurrences, and is therefore distinct from the rare-pattern mining in~\cite{tauhid2026rpgae}. Base detector parameters never change during the interaction.

\textbf{Single-detector defenders.} Study~2 replaces the ensemble by one detector at a time: the autoencoder, Isolation Forest, or RID above, or a graph autoencoder (GAE) adapted from the base model of RPG-AE~\cite{tauhid2026rpgae}. The GAE is a two-layer graph convolutional autoencoder (hidden 128, latent 64; 200 epochs, learning rate 0.05) fitted on a cosine 5-nearest-neighbor graph of the benign pool; a payload is scored on its own 5-nearest-neighbor graph with the reconstruction-based anomaly score of the original implementation. It does not include the rare-pattern (Apriori) boosting of RPG-AE. A one-class SVM alone is not run. With a single detector the weight update has nothing to reweight, so these runs isolate the detector itself; generator adaptation and similarity reranking remain active.

\textbf{Scoring.} For payload $X_t$, each raw score vector is min-max normalized over the full payload, yielding a component matrix $C_t\in[0,1]^{|X_t|\times M}$ with rows $c(x)$. The ensemble score is
\begin{equation}
s_t(x)=w_t^{\top}c(x),\qquad w_t\in\Delta^{M-1},
\end{equation}
with $w_1$ uniform. Inspection uses $\pi_t$ induced by $s_t$.

\textbf{Pairwise weight learning.} From the revealed set, let $P_t$ be the confirmed positive and negative pairs. The defender takes one regularized gradient step on the logistic ranking loss
\begin{equation}
\mathcal{L}_t(w)=\frac{1}{|P_t|}\sum_{(i,j)\in P_t}\log\!\bigl(1+e^{-w^\top(c_i-c_j)}\bigr)+\frac{\lambda_{\text{reg}}}{2}\|w\|_2^2,
\label{eq:pairwise}
\end{equation}
where $c_i,c_j$ are rows of the \emph{same} full-payload matrix $C_t$, followed by clipping negative entries and renormalizing to the simplex (step size 0.2, $\lambda_{\text{reg}}=10^{-3}$). If $L_t$ contains no positive or no negative, no update occurs. The updated $w_{t+1}$ is used in the next round; it never changes round $t$'s inspection. Normalizing positives and negatives separately would destroy the comparability on which~\eqref{eq:pairwise} depends, so we avoid it explicitly.

\textbf{Similarity reranking.} Let $T_t$ be the confirmed positives. The post-feedback score is
\begin{equation}
\hat s_t(x)=s_t(x)+\lambda_{\text{sim}}\max_{z\in T_t}\max\{0,\cos(x,z)\},
\label{eq:sim}
\end{equation}
with $\lambda_{\text{sim}}=0.25$ and a zero bonus if $T_t=\emptyset$. Reranking propagates sparse labels to similar uninspected records but triggers no further inspection.

\subsection{Generators}\label{sec:attacker}

All generators are initialized from the real positives of the dataset and receive the same feedback channels: the summary $q_t$ and a surrogate $f_\psi$, a two-hidden-layer MLP (128 units, ReLU) fitted each round by mean-squared error to the post-feedback scores $\hat s_t$ of the whole payload (40 full-batch Adam epochs). Generated rows are binary. Let $\mu$ be the per-feature frequency of real positives and $\rho$ their rounded mean active-feature count.

\textbf{Candidate sampler (non-neural).} Each round it draws 256 candidates: features are sampled from $0.55\,\mu+0.45\,q_t$ and mixed with copies of real positives, 8\% of bits are flipped, and each row is repaired to exactly $\rho$ active features. When adaptation is enabled it selects 13 candidates greedily, minimizing
\begin{equation}
f_\psi(x)+0.25\|x-q_t\|_2^2/D+0.5\,(\|x\|_1-\rho)^2/D^2
\end{equation}
minus a diversity bonus ($0.08\times$ mean pairwise distance). Without adaptation it selects candidates uniformly at random and keeps $q_t$ fixed. Because every candidate is repaired to exactly $\rho$ active features, the density term (weight 0.5, the plausibility weight $\lambda_{\text{real}}$) is constant for this sampler and cannot influence its selection.

\textbf{GAN-style generator.} A generator network maps 32-dimensional Gaussian noise through two 128-unit layers (LeakyReLU, BatchNorm) to sigmoid feature probabilities. It is initialized by 200 steps of binary cross-entropy against resampled real positives. There is \emph{no discriminator} in this path; the name reflects architecture and lineage, not adversarial GAN training.

\textbf{Diffusion-style generator.} A time-conditioned MLP denoiser (two 128-unit layers, LayerNorm, SiLU, 32-dimensional sinusoidal time embedding) is trained for 200 steps to reconstruct real positives from Bernoulli corruption toward $\mu$ over 50 levels (linear $\beta$ from $10^{-4}$ to 0.02), with a density penalty. Generation is a single denoising prediction from the terminal noise level, not a full reverse chain~\cite{austin2021d3pm}.

\textbf{Neural adaptation.} When enabled, each neural generator takes 40 Adam steps per round on batches of 64 soft samples, minimizing
\begin{equation}
\begin{split}
\mathcal{L}_G={}&\bar f_\psi+0.25\,\overline{\|p-q_t\|_2^2}/D\\
&+0.5\,(\mathcal{L}_{\text{dens}}+\mathcal{L}_{\text{marg}})-0.05\,\overline{d(p_i,p_j)},
\end{split}
\label{eq:genloss}
\end{equation}
with evasion, alignment, plausibility, and diversity terms in that order. Here $p\in[0,1]^D$ are sigmoid probabilities, bars denote means over the batch, $\mathcal{L}_{\text{dens}}=\overline{\bigl((\|p\|_1-\rho)/D\bigr)^2}$ penalizes deviation of the expected active count from $\rho$, and $\mathcal{L}_{\text{marg}}=\frac{1}{D}\sum_{j=1}^{D}(\bar p_j-\mu_j)^2$, with $\bar p_j$ the batch mean of feature $j$, penalizes deviation of the batch marginals from $\mu$. Emitted rows are binarized by activating each row's $\rho$ most probable features.

\textbf{Unrealism proxy.} For an emitted batch $A$ we record
\begin{equation}
U(A)=\Bigl(\frac{1}{D}\Bigl(\frac{1}{|A|}\sum_{x\in A}\|x\|_1-\rho\Bigr)\Bigr)^2+\frac{1}{D}\sum_{j=1}^{D}\bigl(\bar A_j-\mu_j\bigr)^2,
\end{equation}
where $\bar A_j=\frac{1}{|A|}\sum_{x\in A}x_j$. This is a statistical proxy; it does not check co-occurrence validity, temporal order, or executability.

\begin{algorithm}[t]
\caption{One run of the oracle-mediated loop}\label{alg:loop}
\begin{algorithmic}[1]
\REQUIRE benign pool, real positives, rounds $T$, budget $k$, sizes $b,a$, flags \textsc{AdaptG}, \textsc{AdaptW}, $\lambda_{\text{sim}}$
\STATE Fit AE, IF, OC-SVM, RID on the benign pool; $w_1\leftarrow$ uniform; $q_1\leftarrow\mathbf{0}$
\STATE Initialize $\mathcal{G}$ from real positives
\FOR{$t=1$ \TO $T$}
\STATE $B_t\leftarrow$ $b$ benign rows; $A_t\leftarrow\mathcal{G}(q_t)$ (surrogate-guided only if \textsc{AdaptG} and $t>1$)
\STATE $X_t\leftarrow B_t\cup A_t$; $C_t\leftarrow$ payload-normalized components; $s_t\leftarrow C_t w_t$
\STATE Oracle reveals $L_t$ for $\Top_k(s_t)$ \hfill\emph{(inspection metrics)}
\STATE \textbf{if} \textsc{AdaptW}: $w_{t+1}\leftarrow$ step on~\eqref{eq:pairwise} using rows of $C_t$ \textbf{else} $w_{t+1}\leftarrow w_t$
\STATE $\hat s_t\leftarrow$ \eqref{eq:sim} \hfill\emph{(post-feedback metrics)}
\STATE Fit surrogate $f_\psi$ to $(X_t,\hat s_t)$
\STATE \textbf{if} \textsc{AdaptG}: $q_{t+1}\leftarrow\Gamma(M_t)$; update $\mathcal{G}$ via~\eqref{eq:genloss} (neural) \textbf{else} $q_{t+1}\leftarrow q_t$
\ENDFOR
\end{algorithmic}
\end{algorithm}

\section{Evaluation Protocol}\label{sec:protocol}

\subsection{Two evaluation stages}

Because the similarity bonus uses labels released for the same payload, ranking metrics computed after reranking can count records that were promoted into the head of the list but never inspected. We therefore record every metric at two stages: \emph{inspection} metrics use the initial scores $s_t$ that determined which records the oracle labeled; \emph{post-feedback} metrics use $\hat s_t$. The primary endpoint is inspection recall@$k$, the fraction of generated positives among the inspected records. With $a=13$ generated positives and $k=9$, inspection recall cannot exceed $9/13=69.23\%$. We also report escape rate ($1-$recall), nDCG@$k$~\cite{jarvelin2002ndcg}, the payload-level ROC AUC of the inspection scores (recomputed from saved payloads; below 0.5 means generated attacks score lower than benign rows on average), and the unrealism proxy.

\subsection{Study 1: matched controls}

Five conditions isolate the adaptive mechanisms (Table~\ref{tab:conditions}). A frozen generator keeps its initial parameters (and, for the candidate sampler, its initial summary and random selection) but continues drawing fresh samples. The both-frozen condition retains similarity reranking, so it differs from the full condition only in the two learning updates.

\begin{table}[t]\centering
\caption{Control conditions of Study~1. All other settings are shared.}\label{tab:conditions}
\footnotesize\setlength{\tabcolsep}{4pt}
\begin{tabular}{lccc}\toprule
Condition & Generator adaptation & Weight learning & Similarity \\\midrule
Full & on & on & on \\
Frozen generator & off & on & on \\
Frozen weights & on & off & on \\
Both frozen & off & off & on \\
No similarity & on & on & off \\\bottomrule
\end{tabular}
\end{table}

\textbf{Matched randomness.} Within a dataset/generator/seed group, all conditions share initialization, benign batches, and per-round random streams for generation and for adaptation, with streams reset each round so that an update skipped in one condition cannot shift later draws. Consequently, frozen-generator and both-frozen runs receive identical generated payloads in every round, and their difference isolates weight learning on identical inputs.

\textbf{Contrasts.} For each setting we compute seven paired contrasts on run-level means: weight learning given a fixed generator (frozen generator $-$ both frozen) and given an adaptive generator (full $-$ frozen weights); generator adaptation given fixed weights (frozen weights $-$ both frozen) and given adaptive weights (full $-$ frozen generator); both updates (full $-$ both frozen); their interaction (full $-$ frozen generator $-$ frozen weights $+$ both frozen); and the total effect of similarity (full $-$ no similarity), which also includes the downstream effect of similarity on the surrogate and generator.

\subsection{Study 2: single detectors and ablations}

Seven further conditions each change one setting of the full loop: the defender is a single detector (AE, IF, RID or GAE) instead of the ensemble; the oracle compressor is the medoid or the mask instead of the mean; or the plausibility weight is $\lambda_{\text{real}}=0$ instead of 0.5. All use the same seeds and random streams as Study~1, and each run is contrasted with the Study~1 full run of the same group (condition $-$ full). An automated check confirmed for every run that its benign backgrounds in all 30 rounds and its first generated batch are identical to those of the matched full run.

\subsection{Study 3: held-out real anomalies}

Studies 1 and 2 evaluate only generated positives. Study~3 asks whether the loop helps rank \emph{real} anomalies that it never sees. Before any fitting, each dataset is split once per seed, identically for all five conditions: the distinct positive feature vectors are divided in half, so that no held-out positive has an identical copy among the training positives; one half initializes the generators and the other is held out (at most 500 rows). Twenty percent of benign rows (at most 5{,}000) are held out from detector fitting and from the round backgrounds. The loop then runs as in Study~1 on the remaining data; the held-out rows never reach the oracle, the generators, the surrogate, or the weight update. After fitting (round 0) and after every round, the current defender scores the held-out set at two stages: \emph{base}, with the current ensemble weights, and \emph{feedback}, with the base score plus $\lambda_{\text{sim}}$ times the cosine similarity to the bank of all generated attacks confirmed so far, which mimics an analyst's case library. We report AUC, average precision (AP), and R-precision (the share of real anomalies among the top $n_{\text{pos}}$), and use the same five conditions and contrasts as Study~1 plus the learning gain (round 30 $-$ round 0) of the full loop. AP depends on the held-out prevalence, which is recorded per dataset.

\subsection{Statistics and validation (all studies)}

\textbf{Statistics.} Each run contributes one mean over all 30 rounds (primary window) and one over the last 10 rounds (secondary window); Study~3 uses the value after round 30. The five seed-level paired differences give a 95\% Student-$t$ interval; rounds are dependent and are not treated as replications. Generator-pooled Study~3 values average the three generators within each seed before forming the interval. We apply no multiple-comparison correction and treat all intervals as exploratory.

\textbf{Validation.} Every run stores its configuration, input-data hashes, a hash of the implementation, per-round metrics and weights, and the full scored payload of every round. For all 825 Study~1 runs and 24{,}750 payloads, an automated check confirmed matched configurations and inputs, unchanged generator parameters and buffers under freezing, unchanged weights under freezing, identical initial samples and scores and identical benign backgrounds across matched conditions, identical generated rows across the two generator-frozen conditions, inspection membership and both metric stages reproducible from saved scores, and equality of the two stages when similarity is disabled. Study~3 additionally checked that the held-out split is identical across the conditions of a seed.

\section{Experimental Setup}\label{sec:setup}

\begin{table*}[t]\centering\caption{The eleven datasets. ``Pos.\ = benign'' counts positive rows whose full feature vector also occurs among benign rows (no feature-based detector can separate them); ``Dup.\ rows'' counts rows whose vector appears more than once. ``Benign used'' is the benign pool after the seeded 20{,}000-row cap for large tables. Generated rows are binarized to the target density $\rho$ (rounded mean active count of the real positives); the last column is the share of benign rows with at least $\rho$ active features. On CICIoMT2024, KDD-probe, KDD-U2R and Covertype every benign row has at least $\rho$ active features, so the last column carries no information there.}\label{tab:datasets}
\footnotesize\setlength{\tabcolsep}{3.4pt}\begin{tabular}{lrrrrrrrcrr}\toprule
Dataset & Rows & Feat. & \shortstack{Positives\\(\%)} & \shortstack{Unique\\pos.\ vec.} & \shortstack{Pos.\ =\\benign} & \shortstack{Dup.\\rows} & \shortstack{Benign\\used} & \shortstack{Median active, benign / pos.\\(pos.\ range)} & $\rho$ & \shortstack{Benign\\$\geq\rho$ (\%)} \\\midrule
\multicolumn{11}{l}{\emph{Provenance}} \\
Clearscope & 12,106 & 295 & 13 (0.11) & 11 & 0 & 11,760 & 12,093 & 10 / 20 (7--89) & 28 & 2.2 \\
StreamSpot & 600 & 193 & 100 (16.67) & 10 & 0 & 105 & 500 & 63 / 95 (88--97) & 95 & 8.6 \\
\multicolumn{11}{l}{\emph{Network}} \\
CICIoMT2024 & 55,000 & 80 & 5,000 (9.09) & 668 & 623 & 41,162 & 20,000 & 24 / 24 (24--24) & 24 & 100.0 \\
KDD-probe & 64,759 & 82 & 4,166 (6.43) & 74 & 1,462 & 64,648 & 20,000 & 4 / 3 (3--4) & 3 & 100.0 \\
KDD-U2R & 60,821 & 82 & 228 (0.37) & 7 & 95 & 60,767 & 20,000 & 4 / 3 (3--5) & 3 & 100.0 \\
\multicolumn{11}{l}{\emph{Tabular}} \\
aPascal & 12,695 & 64 & 176 (1.39) & 113 & 53 & 9,163 & 12,519 & 7 / 6 (0--9) & 5 & 76.2 \\
AID362 & 4,279 & 117 & 60 (1.40) & 51 & 32 & 2,130 & 4,219 & 8 / 9 (2--19) & 10 & 41.4 \\
Reuters-corn & 12,897 & 100 & 237 (1.84) & 212 & 1 & 11,971 & 12,660 & 0 / 8 (1--32) & 9 & 0.6 \\
Monkeypox & 25,000 & 11 & 15,909 (63.64) & 1,021 & 15,867 & 23,976 & 9,091 & 4 / 5 (1--9) & 5 & 43.6 \\
Covertype & 581,012 & 44 & 2,747 (0.47) & 11 & 2,747 & 580,937 & 20,000 & 2 / 2 (2--2) & 2 & 100.0 \\
CelebA-bald & 202,599 & 39 & 4,547 (2.24) & 3,597 & 1,838 & 88,616 & 20,000 & 9 / 8 (1--18) & 8 & 67.7 \\
\bottomrule\end{tabular}\end{table*}

\textbf{Datasets.} We use eleven binary datasets in three families (Table~\ref{tab:datasets}). \emph{Provenance:} Clearscope is the ProcessAll view of DARPA TC Engagement~3~\cite{berrada2020baseline}, with 295 binary features describing process events, executables, parents and network activity. StreamSpot~\cite{manzoor2016streamspot} is represented with one row per provenance graph (100 drive-by-download attack graphs and 500 benign graphs); the 193 features record, for each source-type/edge-type/destination-type triple, whether it occurs and whether its share of the graph's edges reaches the benign median and 90th percentile, plus benign quartiles of the graph's edge count. \emph{Network:} KDD-probe and KDD-U2R are the probe and user-to-root attack classes of KDD Cup~'99~\cite{tavallaee2009kdd}; for CICIoMT2024~\cite{dadkhah2024ciciomt} (WiFi/MQTT flows) the anomalies are the four reconnaissance classes (port scan, OS scan, vulnerability scan, ping sweep), numeric features are cut at benign quartiles and one-hot encoded, and the inter-arrival-time column is dropped because its values track capture time. \emph{Tabular:} aPascal, AID362, Reuters-corn, Monkeypox, Covertype and CelebA-bald come from categorical outlier collections~\cite{pang2016outlier,pires_categorical}, one-hot encoded into transactional form. Their sources are the aPascal object-attribute annotations~\cite{farhadi2009attributes}, the PubChem AID362 bioassay~\cite{schierz2009bioassay}, the corn category of Reuters-21578~\cite{lewis1997reuters}, the Covertype forest data~\cite{blackard1999covertype} and CelebA face attributes~\cite{liu2015celeba}; Monkeypox is a \emph{synthetic} table of 25{,}000 patient records with 11 symptom features, distributed publicly on Kaggle. For the five largest tables, a seeded subsample of 20{,}000 benign rows, identical across a matched group, keeps the one-class SVM tractable.

Several properties matter for interpretation. Many rows are duplicated feature vectors, and in several datasets a large share of positives are identical to some benign vector, which no feature-based detector can separate (all positives in Covertype and nearly all in Monkeypox, 15{,}867 of 15{,}909). In Monkeypox the ``anomaly'' label is the majority class of the source data (15{,}909 of 25{,}000 rows); inside the loop prevalence is still fixed by construction, but the source labels are not rare. StreamSpot's 100 attack graphs collapse to only 10 distinct vectors. Finally, generated rows are binarized to the target density $\rho$: on Clearscope $\rho=28$ exceeds the active count of 97.8\% of benign rows, so density alone places generated rows near the top of many rankings, while on CICIoMT2024, KDD-probe, KDD-U2R and Covertype every benign row has at least $\rho$ active features, so density alone does not distinguish generated rows there.

\textbf{Settings.} Each run has $T=30$ rounds, $b=512$ benign rows, $a=13$ generated positives, and $k=9$ (payload prevalence $13/525=2.48\%$). StreamSpot has fewer than 512 benign graphs, so its backgrounds are drawn with replacement. The autoencoder trains for 50 epochs (batch 1{,}024, Adam, learning rate $10^{-3}$); the surrogate for 40 epochs per round; neural generators for 200 initialization steps and 40 adaptation steps per round. Unless a condition changes them, we use mean compression, $\lambda_{\text{sim}}=0.25$, and $\lambda_{\text{real}}=0.5$. Seeds are 42--46. Each study has 11 datasets $\times$ 3 generators $\times$ 5 seeds $=165$ matched groups: Study~1 runs 5 conditions per group (825 runs, 24{,}750 rounds), Study~2 seven (1{,}155 runs), and Study~3 five (825 runs). All runs used Python 3.12.2, NumPy 1.26.4, pandas 2.2.2, scikit-learn 1.5.1~\cite{pedregosa2011sklearn}, PyTorch 2.4.1~\cite{paszke2019pytorch}, SciPy 1.13.1 and PyTorch Geometric 2.6.1, one thread per run, on a university computing cluster.

\section{Results}\label{sec:results}

\begin{table*}[t]\centering\caption{Study~1: number of the 33 dataset/generator settings whose 95\% paired seed-level interval lies above / below / across zero, for each contrast. Inspection metrics use the scores that chose the inspected records; nDCG is post-feedback; AUC is computed over the whole payload from saved scores. The last column is the median effect on inspection recall over the 33 settings. For the two generator contrasts, a \emph{negative} effect means that generator adaptation lowered the defender's recall, i.e.\ increased evasion.}\label{tab:summary}
\footnotesize\setlength{\tabcolsep}{5pt}\begin{tabular}{lccccr}\toprule
Contrast & \shortstack{Inspection recall\\all rounds} & \shortstack{Inspection recall\\last 10 rounds} & \shortstack{Post-feedback\\nDCG@9} & \shortstack{Inspection\\AUC} & \shortstack{Median\\(pp)} \\\midrule
Weights $\mid$ fixed generator & 11 / 0 / 22 & 11 / 0 / 22 & 13 / 0 / 20 & 12 / 2 / 19 & +0.4 \\
Weights $\mid$ adaptive generator & 21 / 0 / 12 & 20 / 0 / 13 & 20 / 0 / 13 & 14 / 1 / 18 & +8.4 \\
Generator $\mid$ fixed weights & 7 / 19 / 7 & 3 / 17 / 13 & 7 / 19 / 7 & 4 / 26 / 3 & -6.2 \\
Generator $\mid$ adaptive weights & 6 / 16 / 11 & 3 / 11 / 19 & 6 / 18 / 9 & 4 / 22 / 7 & -1.7 \\
Both updates vs.\ both frozen & 10 / 15 / 8 & 9 / 10 / 14 & 10 / 15 / 8 & 8 / 21 / 4 & -0.5 \\
Interaction & 17 / 5 / 11 & 12 / 4 / 17 & 17 / 4 / 12 & 12 / 4 / 17 & +3.8 \\
Similarity (full $-$ no sim.) & 7 / 0 / 26 & 5 / 1 / 27 & 17 / 0 / 16 & 6 / 0 / 27 & +0.7 \\
\bottomrule\end{tabular}\end{table*}

Table~\ref{tab:summary} summarizes Study~1 over all 33 dataset/generator settings; per-setting means, intervals, unrealism values and trajectories for all studies are collected in Appendix~\ref{app:full}. Three regimes recur. In nine settings the full loop operates near the 69.23\% recall ceiling (Clearscope and Reuters-corn with all generators, and the candidate sampler on StreamSpot, CICIoMT2024 and KDD-probe), which compresses every effect. In a few settings the generated attacks are almost never inspected (AID362 and Monkeypox with neural generators), so revealed sets contain no positives and no learning occurs. Between these extremes the mechanisms separate clearly.

\subsection{RQ1: Does generator adaptation increase evasion?}

Yes, often, and most reliably for the candidate sampler. Against fixed weights, generator adaptation lowers inspection recall with an interval below zero in 19 of 33 settings and raises it in 7 (Table~\ref{tab:summary}); against adaptive weights the split is 16 to 6. The candidate sampler evades in 10 of 11 datasets against fixed weights (and 9 of 11 against adaptive weights), with effects as large as $-62.92$ points [$-64.25$, $-61.60$] on Covertype. The neural generators are mixed: the diffusion-style generator evades in 6 datasets and becomes easier to detect in 3, the GAN-style generator in 3 and 4. Evasion is strong on the network data, where it reaches $-54.56$ points [$-59.37$, $-49.76$] for KDD-probe/GAN-style, whereas on CICIoMT2024/GAN-style adaptation \emph{raises} recall by 13.74 points [7.60, 19.89]. Payload AUC shows the same pressure: under the full loop, generated attacks score below benign rows on average in eight settings (AID362 and CelebA-bald with both neural generators, Covertype/diffusion-style and all three Monkeypox generators), against three under both-frozen controls, and generator adaptation lowers AUC in 26 of 33 settings against fixed weights.

Adaptation does not always buy realism. The unrealism proxy rises under adaptation for 11 of 11 diffusion-style and 8 of 11 GAN-style settings, but only 3 of 11 candidate settings (Appendix~\ref{app:full}).

\subsection{RQ2: Does ensemble-weight learning help?}

It is the defender's most reliable mechanism. Against a fixed generator, where both conditions see identical payloads, weight learning improves recall with an interval above zero in 11 of 33 settings and below zero in none, for example +11.95 points [10.02, 13.88] on Clearscope/GAN-style and +19.85 on aPascal/candidate. Against an adaptive generator it improves recall in 21 settings and never reduces it (median +8.4 points), including all nine network settings (Table~\ref{tab:family}); the largest gains are +51.59 on aPascal/GAN-style, +46.67 [41.01, 52.33] on CICIoMT2024/diffusion-style, +43.13 [38.09, 48.17] on CICIoMT2024/GAN-style, +42.72 on aPascal/diffusion-style and +41.95 on aPascal/candidate. This second contrast is less clean than the first: with an adaptive generator the two conditions no longer see identical payloads, because the generator adapts against a different defender in each, so the effect combines better weighting with a different attacker trajectory. Results are unchanged in the last-10-round window (20 positive, 0 negative) and for post-feedback nDCG (20 / 0).

\begin{table}[t]\centering\caption{Inspection-recall contrasts by data family (intervals above / below / across zero; all rounds). Numbers of settings: Provenance 6, Network 9, Tabular 18.}\label{tab:family}
\scriptsize\setlength{\tabcolsep}{3pt}\begin{tabular}{lccc}\toprule
Contrast & Provenance & Network & Tabular \\\midrule
Weights $\mid$ fixed generator & 3 / 0 / 3 & 1 / 0 / 8 & 7 / 0 / 11 \\
Weights $\mid$ adaptive generator & 5 / 0 / 1 & 9 / 0 / 0 & 7 / 0 / 11 \\
Generator $\mid$ fixed weights & 2 / 3 / 1 & 2 / 7 / 0 & 3 / 9 / 6 \\
Generator $\mid$ adaptive weights & 0 / 2 / 4 & 2 / 6 / 1 & 4 / 8 / 6 \\
Both updates vs.\ both frozen & 3 / 2 / 1 & 2 / 6 / 1 & 5 / 7 / 6 \\
Similarity (full $-$ no sim.) & 2 / 0 / 4 & 2 / 0 / 7 & 3 / 0 / 15 \\
\bottomrule\end{tabular}\end{table}

\textbf{Feedback availability.} Weight updates occur only in rounds whose inspected set contains both classes. The full loop averages 11.1 such rounds out of 30, but the condition fails at both extremes: when the generator is rarely inspected (Monkeypox, AID362/GAN-style) or when detection saturates (StreamSpot/candidate, 0.0 mixed rounds at the ceiling). Learning is most active at intermediate difficulty, for example 25--27 mixed rounds on Covertype, KDD-U2R and CelebA-bald (Appendix~\ref{app:full}).

\subsection{Joint effects: who wins the race?}

With both updates enabled, the full loop beats the both-frozen control in 10 settings and loses in 15 (Table~\ref{tab:summary}). The outcome depends on the generator: against the candidate sampler the defender comes out behind in 8 of 11 datasets, whereas the neural generators split evenly (GAN-style: 4 defender wins, 3 losses; diffusion-style: 4 and 4). The extremes illustrate both directions. On CICIoMT2024/GAN-style the full loop gains +56.87 points [52.13, 61.61] because adaptation moved the generator into regions the ensemble then learned to rank highly (both-frozen recall 0.21\%, full 57.08\%). On Covertype/candidate it loses $-34.87$ [$-42.04$, $-27.70$]: weight learning recovers part of what the adaptive sampler takes away (frozen weights 5.13\%, full 33.18\%), but not the both-frozen level of 68.05\%. The interaction is positive in 17 settings: weight learning is worth most precisely when the generator adapts.

Large joint gains must be read together with the generator contrasts. On aPascal/GAN-style the frozen generator is never inspected (0.00\%), so weight learning alone has nothing to learn from; adaptation makes the generator slightly easier to catch (+3.74 [0.57, 6.92]), which creates mixed feedback, and only then do weights learn (full 55.33\%). Such a gain reflects a generator that became catchable combined with a defender that can exploit it, not a defender that became robust to a fixed threat.

\subsection{RQ3: Does similarity reranking help?}

Modestly, and never harmfully. The full loop improves post-feedback nDCG@9 over the no-similarity loop in 17 of 33 settings with no negative interval, most strongly on Covertype (+21.5 and +27.3 nDCG points with the candidate and GAN-style generators) and CelebA-bald/candidate (+16.9). Its effect on inspection recall, which reflects only downstream changes to weights and generators, is positive in 7 settings and negative in none. Because the bonus acts on the payload whose labels were just revealed, post-feedback gains measure feedback-assisted prioritization, not additional confirmed detections.

\subsection{Study 2: detectors, compressors, and plausibility}

\begin{table}[t]\centering\caption{Study~2: each condition changes one setting of the full loop; effects are seed-paired differences condition $-$ full over the 33 settings (intervals above / below / across zero, all rounds). Single-detector rows replace the AE/IF/OC-SVM/RID ensemble; positive recall means the single detector beat the ensemble. Last column: median effect on inspection recall (pp).}\label{tab:ext}
\scriptsize\setlength{\tabcolsep}{2.4pt}\begin{tabular}{lcccr}\toprule
Condition & \shortstack{Insp.\\recall} & \shortstack{Post-fb.\\nDCG} & \shortstack{Unreal-\\ism} & \shortstack{Med.\\(pp)} \\\midrule
AE only & 20 / 3 / 10 & 19 / 4 / 10 & 6 / 13 / 14 & +1.9 \\
IF only & 0 / 26 / 7 & 0 / 26 / 7 & 19 / 1 / 13 & -39.3 \\
RID only & 0 / 26 / 7 & 0 / 27 / 6 & 20 / 1 / 12 & -27.5 \\
GAE only & 0 / 25 / 8 & 0 / 25 / 8 & 7 / 10 / 16 & -47.6 \\
\midrule
Medoid compressor & 1 / 5 / 27 & 1 / 2 / 30 & 9 / 0 / 24 & +0.0 \\
Mask compressor & 0 / 4 / 29 & 0 / 2 / 31 & 2 / 4 / 27 & -0.1 \\
No plausibility ($\lambda_{\text{real}}=0$) & 3 / 0 / 30 & 4 / 0 / 29 & 10 / 0 / 23 & +0.0 \\
\bottomrule\end{tabular}\end{table}

\begin{table}[t]\centering\caption{Single detectors against the ensemble: inspection recall of the full loop with one detector minus the full loop with the ensemble (pp, all rounds), averaged over the three generators per seed; $\uparrow$/$\downarrow$: 95\% interval over the five seeds above/below zero. First column: ensemble recall (\%), generator-averaged.}\label{tab:detectors}
\scriptsize\setlength{\tabcolsep}{2.6pt}\begin{tabular}{lrcccc}\toprule
Dataset & Ens. & AE & IF & RID & GAE \\\midrule
Clearscope & 67.6 & +1.0$^{\uparrow}$ & -54.6$^{\downarrow}$ & -8.3$^{\downarrow}$ & -67.6$^{\downarrow}$ \\
StreamSpot & 66.7 & -10.8$^{\downarrow}$ & -22.5$^{\downarrow}$ & -31.2$^{\downarrow}$ & -66.7$^{\downarrow}$ \\
\midrule
CICIoMT2024 & 59.5 & +7.0$^{\uparrow}$ & -58.8$^{\downarrow}$ & -59.1$^{\downarrow}$ & -59.5$^{\downarrow}$ \\
KDD-probe & 52.4 & +16.0$^{\uparrow}$ & -48.2$^{\downarrow}$ & -30.3$^{\downarrow}$ & -51.8$^{\downarrow}$ \\
KDD-U2R & 49.4 & +18.6$^{\uparrow}$ & -45.4$^{\downarrow}$ & -31.0$^{\downarrow}$ & -49.0$^{\downarrow}$ \\
\midrule
aPascal & 52.5 & -2.3 & -52.5$^{\downarrow}$ & -52.4$^{\downarrow}$ & -51.7$^{\downarrow}$ \\
AID362 & 3.9 & +4.8$^{\uparrow}$ & -3.9$^{\downarrow}$ & -2.8$^{\downarrow}$ & -3.9$^{\downarrow}$ \\
Reuters-corn & 67.9 & -4.6$^{\downarrow}$ & -62.9$^{\downarrow}$ & -47.5$^{\downarrow}$ & -67.1$^{\downarrow}$ \\
Monkeypox & 0.4 & +2.4$^{\uparrow}$ & -0.3$^{\downarrow}$ & -0.2 & +0.1 \\
Covertype & 27.7 & +16.9$^{\uparrow}$ & -26.3$^{\downarrow}$ & -26.2$^{\downarrow}$ & -26.7$^{\downarrow}$ \\
CelebA-bald & 6.1 & +3.8$^{\uparrow}$ & -6.0$^{\downarrow}$ & -5.9$^{\downarrow}$ & -6.1$^{\downarrow}$ \\
\bottomrule\end{tabular}\end{table}

\begin{figure*}[t]
\centering
\includegraphics[width=\textwidth]{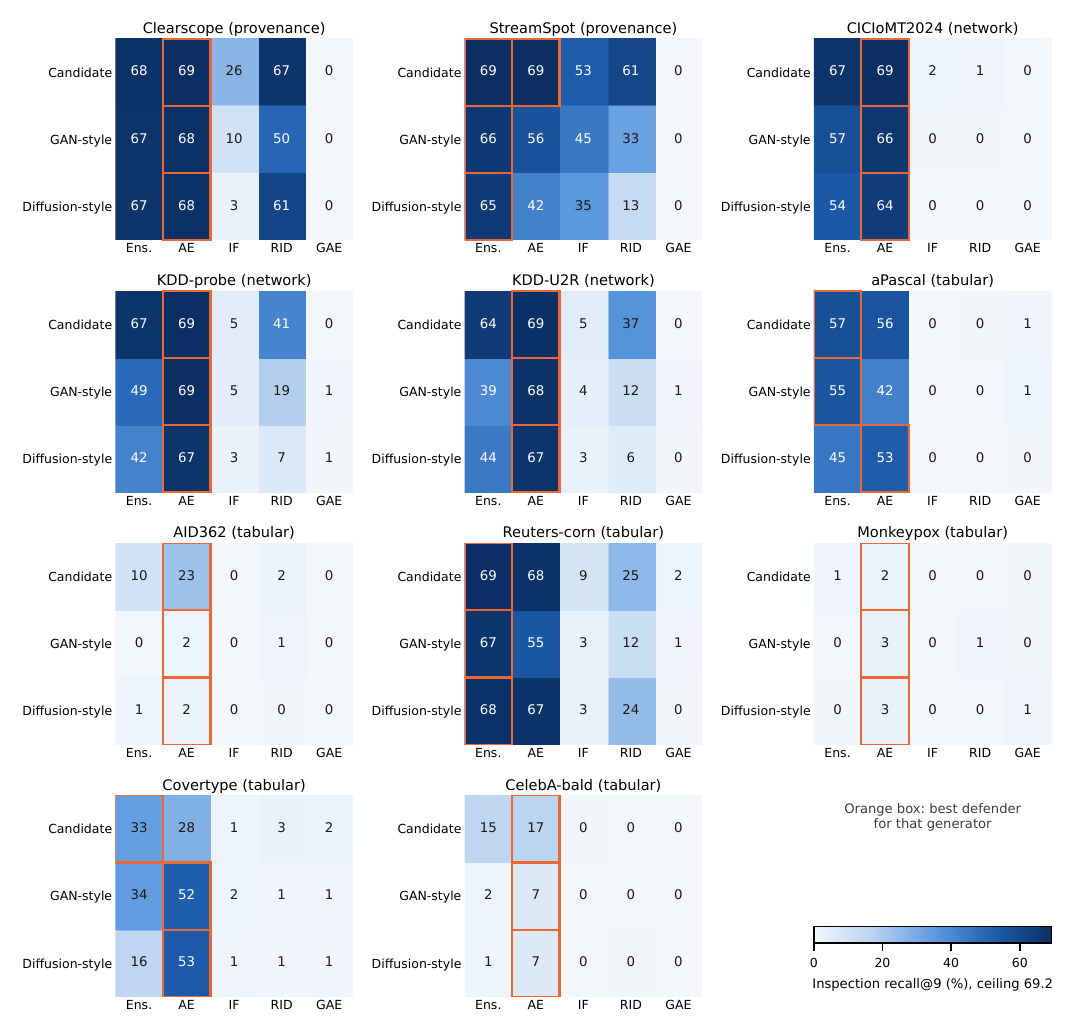}
\caption{Mean inspection recall@9 (\%, five seeds, all 30 rounds) of the full loop for each generator (rows) and defender (columns) on every dataset. Ens.\ is the AE/IF/OC-SVM/RID ensemble with weight learning; the other columns use one detector alone. Each run faces a generator that adapts against that particular defender. Orange boxes mark the best defender for each generator. Paired intervals for the single-detector differences are in Tables~\ref{tab:ext} and~\ref{tab:detectors} and in Appendix~\ref{app:full}.}
\label{fig:heatmap}
\end{figure*}

\textbf{The ensemble is outperformed by its own autoencoder.} Replacing the ensemble by Isolation Forest, RID or the GAE lowers inspection recall in 25--26 of 33 settings and never raises it, by a median of 27.5 to 47.6 points (Table~\ref{tab:ext}). Figure~\ref{fig:heatmap} shows the full picture by dataset and generator. The autoencoder alone, however, beats the ensemble in 20 settings and is worse in only 3. Averaged over generators (Table~\ref{tab:detectors}), it is better on eight datasets, by up to +18.6 points on KDD-U2R and +16.9 on Covertype, and worse on StreamSpot ($-10.8$) and Reuters-corn ($-4.6$). Thirty rounds of pairwise learning therefore do not concentrate the weights enough on the best component; the ensemble protects against choosing a poor detector, at a cost against the best one. The GAE, built for process graphs, is weak in this payload-level role (median $-47.6$ points); one possible reason, which we have not tested, is that each 525-row payload is scored on its own small neighborhood graph rather than on the graph the model was fitted to.

\textbf{Compressors and plausibility barely matter.} Medoid and mask compression differ from the mean in at most 6 of 33 settings, mostly slightly negative, with median effects near zero. Removing the plausibility term never lowers recall (3 positive, 30 inconclusive) but raises the unrealism of generated rows in 10 settings: it makes attacks less realistic without making them more evasive. For the candidate sampler the condition is identical to the full loop by construction (Section~\ref{sec:attacker}).

\subsection{RQ4: Do gains transfer to held-out real anomalies? (Study 3)}

\begin{table*}[t]\centering\caption{Held-out real anomalies. Before any fitting, half of the distinct positive vectors (at most 500 rows) and 20\% of benign rows (at most 5{,}000) are withheld; the loop never sees them. Values are generator-averaged, feedback stage (base score plus similarity to all generated attacks confirmed so far). ``Prevalence'' is the share of real anomalies in the held-out set (held-out positives over held-out positives plus held-out benign rows); AP depends on it. ``Twin'' is the share of held-out positives with an identical benign vector. AUC columns: full loop at round 0 (fitted detectors, uniform weights, before any interaction), both-frozen and full loop after round 30. Contrasts in AUC/AP/R-precision points ($\times100$), 95\% interval over 5 seeds; ``Gain'' is full-loop AUC after round 30 minus round 0. $^{\dagger}$: identical in every seed and condition (StreamSpot is separated perfectly from round 0).}\label{tab:heldout}
\scriptsize\setlength{\tabcolsep}{2.2pt}\begin{tabular}{lrrrrrrcccc}\toprule
 & & & & \multicolumn{3}{c}{Held-out AUC} & \multicolumn{3}{c}{Full $-$ both frozen (round 30)} & \\\cmidrule(lr){5-7}\cmidrule(lr){8-10}
Dataset & \shortstack{Held-out\\pos.} & \shortstack{Preval-\\ence (\%)} & \shortstack{Twin\\(\%)} & Round 0 & \shortstack{Both\\frozen} & Full & AUC & AP & R-precision & Gain (AUC) \\\midrule
Clearscope & 7--8 & 0.3 & 0 & 0.979 & 0.975 & 0.978 & +0.3 [-0.5, +1.1] & +12.0$^{\uparrow}$ [+4.0, +19.9] & +9.2$^{\uparrow}$ [+2.3, +16.0] & 0.0 [-0.8, +0.8] \\
StreamSpot & 35--53 & 25.9--34.6 & 0 & 1.000 & 1.000 & 1.000 & 0$^{\dagger}$ & 0$^{\dagger}$ & 0$^{\dagger}$ & +0.0 [0.0, +0.1] \\
\midrule
CICIoMT2024 & 500 & 9.1 & 11 & 0.727 & 0.808 & 0.867 & +5.9$^{\uparrow}$ [+0.9, +10.9] & +9.8$^{\uparrow}$ [+1.0, +18.6] & +11.7$^{\uparrow}$ [+2.6, +20.8] & +14.0$^{\uparrow}$ [+6.8, +21.2] \\
KDD-probe & 500 & 9.1 & 46 & 0.976 & 0.965 & 0.965 & 0.0 [-2.8, +2.8] & +0.4 [-0.8, +1.5] & 0.0 [-2.4, +2.4] & -1.2 [-5.0, +2.6] \\
KDD-U2R & 71--211 & 1.4--4.0 & 40 & 0.993 & 0.993 & 0.966 & -2.7 [-9.0, +3.5] & +3.1 [-3.1, +9.4] & +7.3 [-2.4, +16.9] & -2.7 [-8.9, +3.5] \\
\midrule
aPascal & 77--99 & 3.0--3.8 & 31 & 0.650 & 0.756 & 0.863 & +10.7$^{\uparrow}$ [+4.1, +17.3] & +8.9$^{\uparrow}$ [+3.3, +14.5] & +6.2$^{\uparrow}$ [+1.4, +11.1] & +21.3$^{\uparrow}$ [+18.3, +24.3] \\
AID362 & 30--33 & 3.4--3.8 & 53 & 0.673 & 0.676 & 0.676 & +0.0 [-1.1, +1.1] & +0.3 [-0.1, +0.6] & +0.9 [-0.3, +2.0] & +0.4 [-0.6, +1.3] \\
Reuters-corn & 113--125 & 4.3--4.7 & 0 & 0.993 & 0.993 & 0.993 & 0.0 [-0.1, +0.1] & +0.4 [-1.2, +2.0] & +0.3 [-2.9, +3.6] & +0.0 [-0.1, +0.2] \\
Monkeypox & 500 & 21.6 & 100 & 0.622 & 0.619 & 0.618 & -0.1 [-0.8, +0.6] & +0.2 [-0.7, +1.2] & +0.7 [-0.7, +2.0] & -0.4 [-1.2, +0.4] \\
Covertype & 500 & 9.1 & 100 & 0.972 & 0.980 & 0.953 & -2.7$^{\downarrow}$ [-4.5, -0.8] & -14.2$^{\downarrow}$ [-22.3, -6.2] & -8.6$^{\downarrow}$ [-14.2, -2.9] & -1.9$^{\downarrow}$ [-3.7, -0.1] \\
CelebA-bald & 500 & 9.1 & 39 & 0.704 & 0.742 & 0.744 & +0.3 [-3.4, +3.9] & -2.4 [-6.1, +1.3] & -3.3$^{\downarrow}$ [-6.3, -0.4] & +4.1$^{\uparrow}$ [+0.6, +7.5] \\
\bottomrule\end{tabular}\end{table*}

\begin{figure}[t]
\centering
\includegraphics[width=\columnwidth]{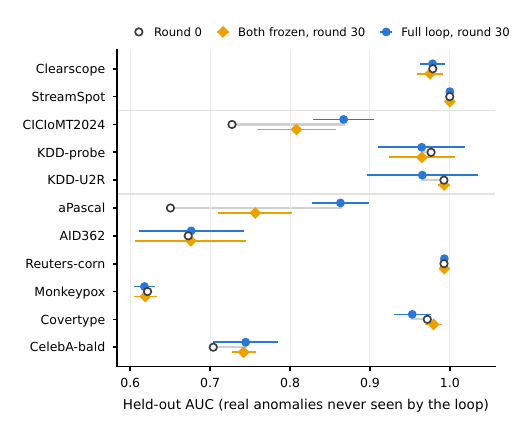}
\caption{Held-out AUC of real anomalies never seen by the loop (generator-averaged, feedback stage): fitted detectors before any interaction (round 0), and after 30 rounds with both updates frozen or with the full loop. Bars: 95\% intervals over five seeds.}
\label{fig:heldout}
\end{figure}

Table~\ref{tab:heldout} and Fig.~\ref{fig:heldout} report how the loop changes the ranking of real anomalies withheld from it. Generator-averaged, the full loop improves on the both-frozen control with an interval above zero on three datasets for AP and R-precision (Clearscope, aPascal, CICIoMT2024) and on two for AUC (aPascal, CICIoMT2024), and is worse on Covertype for all three metrics and on CelebA-bald for R-precision. The positive cases are substantial: over 30 rounds the full loop raises held-out AUC from 0.650 to 0.863 on aPascal (gain +21.3 points [18.3, 24.3]) and from 0.727 to 0.867 on CICIoMT2024 (+14.0 [6.8, 21.2]), and on Clearscope it raises AP by 12.0 points [4.0, 19.9] over the frozen system even though AUC is already 0.98. On CICIoMT2024 most of the gain comes from similarity to the bank of confirmed generated attacks: at round 30 the feedback stage adds 0.275 AUC to the base score under the full loop but only 0.081 under both-frozen controls, which suggests that the attacks the adaptive generator learned to produce resemble the real reconnaissance flows it never saw.

The other datasets explain where transfer cannot occur. StreamSpot and Reuters-corn are separated almost perfectly before any interaction (AUC 1.000 and 0.993). In Covertype all held-out positives have an identical benign twin, in Monkeypox nearly all (99.8\%), and in AID362, KDD-probe and KDD-U2R 40--53\%; in such data the achievable ranking is capped by the benign twins. Covertype is the clearest negative result: the full loop lowers held-out AP by 14.2 points [6.2, 22.3] relative to the frozen system. A plausible explanation, which we have not tested, is that the generated attacks the defender learns to catch differ from the real ones, so following them moves the ensemble away from the configuration that ranked real attacks best. The per-setting results agree: across the 33 dataset/generator settings the full loop beats both-frozen controls on held-out AP in 7, loses in 2, and is inconclusive in 24.

\subsection{Cross-machine reproducibility}\label{sec:repro}

We ran the Study~1 design for Clearscope, aPascal and AID362 (225 runs) a second time, on a different machine, with the same code and package versions. Runs are not bit-identical: 142 of 450 run-window summaries match exactly, frozen-generator conditions differ by at most 0.8 recall points, and adaptive runs by up to 36 points in one aPascal setting, consistent with small floating-point differences amplified over 30 adaptive rounds. The paired conclusions, however, reproduce: across the 63 contrast estimates, the two machines' values correlate at $r=0.997$ for inspection recall and $0.996$ for post-feedback nDCG, 94\% and 92\% keep the same classification (above, below or across zero), and no interval changes from one side of zero to the other. Individual adaptive trajectories should therefore be read as one realization of a chaotic process; the seed-paired contrasts are the robust quantity.

\section{Discussion}\label{sec:discussion}

\textbf{What the evidence supports.} Across eleven datasets the loop behaves like an arms race: adaptive generators find blind spots of a fixed defender, and pairwise weight learning from a nine-record inspection budget is the defender's most dependable response, never significantly harmful to inspection recall in any of the 66 weight-learning contrasts (33 of which compare identical payloads). Similarity reranking is a small, safe addition. The controls also expose two ways an uncontrolled loop would mislead: post-feedback metrics can count uninspected promotions, and joint gains can come from a generator that became catchable rather than a defender that became robust.

\textbf{Simulation is not transfer.} The held-out study shows that improvement against generated attacks can, but need not, carry over to real anomalies. Transfer appeared where generated and real anomalies share structure that the benign data lack (aPascal, CICIoMT2024 reconnaissance flows, Clearscope processes), and failed where real anomalies are indistinguishable from benign records (Covertype). A practical reading is that the loop is safe to deploy as a stress test but should be validated against held-out real anomalies before its learned weights are trusted, and that the case bank of confirmed synthetic attacks can be as useful as the weights themselves.

\textbf{The ensemble question.} An ensemble is a hedge: it avoids the catastrophic losses of IF, RID or GAE used alone, but our pairwise update moves too slowly to match the autoencoder, which is the strongest component on most datasets. Faster or better-conditioned weight learning, or starting from detector-specific priors, may close this gap; so may retraining the base detectors, which our design deliberately excludes.

\textbf{Generators.} The neural generators evade in roughly as many settings as they become easier to detect, so neural adaptation is neither reliably effective nor reliably counterproductive across datasets; which outcome occurs depends on the data. Their unrealism nonetheless rises under adaptation in 19 of 22 settings, so neural evasion often comes at the price of statistical plausibility. We have not tested why; plausible causes are the gap between soft probabilities and hard top-$\rho$ binarization, a surrogate fitted to only 13 positives per round, and the simplified architectures (no discriminator, single-step denoising).

\textbf{Rarity.} The payload prevalence of $2.48\%$ is far above native rarity (about 23 times Clearscope's). At realistic rarity an inspected top-$k$ will often contain no positive, so the weight update and the similarity bonus have nothing to work with; the feedback-availability results already show this failure when the generator is hard to detect. Learning in simulation against synthetic positives and then ranking real records, as Study~3 does, is the realistic deployment path, and its success is dataset-dependent.

\section{Limitations and Threats to Validity}\label{sec:limitations}

\textbf{External validity.} Studies 1 and 2 evaluate only generated positives. Study~3 evaluates real held-out anomalies, but at the prevalence of each split (0.3\% to 35\%) rather than at a common realistic rate, and with at most 500 held-out positives; Clearscope has only 7 or 8 per seed, so its intervals are wide. Generated rows are statistically matched to real positives only through density and marginals; co-occurrence validity, temporal and causal order, and executability are not checked.

\textbf{Data.} Several datasets contain positives identical to benign vectors (all in Covertype and nearly all in Monkeypox), which caps any feature-based ranking. Monkeypox is synthetic, and its anomaly label is the majority class of its source. StreamSpot is represented by a graph-level feature encoding of our own; its attacks collapse to 10 distinct vectors and are separated perfectly. The CICIoMT2024 anomaly class (reconnaissance) and the dropped inter-arrival-time feature are design choices. Large tables use a 20{,}000-row benign subsample.

\textbf{Scope of adaptation.} Base detectors are fitted once; only ensemble weights adapt, and no labeled replay buffer is kept. The GAE is the base model of RPG-AE without its rare-pattern component, scored on payload-level graphs.

\textbf{Statistics and reproducibility.} Five seeds give limited resolution; intervals assume independent, approximately normal seed-level differences; no multiplicity adjustment is applied to the many correlated contrasts. Adaptive runs are sensitive to floating-point differences across machines (Section~\ref{sec:repro}).

\section{Future Work}\label{sec:future}

The held-out results suggest three directions. First, evaluate held-out anomalies at a fixed realistic prevalence (for example one in 10{,}000) with per-anomaly ranks and the number of benign records an analyst would inspect before each, and compare with supervised and semi-supervised references~\cite{gornitz2013toward,ruff2020deepsad}. Second, close the ensemble gap through faster weight learning, detector priors, or base-model updates that raise the scores of confirmed anomalies (for example margin or outlier-exposure terms~\cite{hendrycks2019oe}) rather than treating them as normal training data. Third, make generated attacks realistic beyond marginals: co-occurrence and semantic validity constraints, straight-through binarization for the neural generators, and integration of the full RPG-AE model with its rare-pattern component~\cite{tauhid2026rpgae}. Further provenance datasets with many distinct attack instances would strengthen the provenance family, which currently rests on Clearscope's 11 distinct positives and StreamSpot's 10.

\section{Conclusion}

Adaptive attacker--defender loops are useful for stress-testing anomaly rankers only if their outcomes can be attributed and checked against reality. By separating inspected from post-feedback outcomes, freezing each adaptive component in matched runs, and withholding real anomalies from the loop, we find across eleven datasets that adaptive generators evade fixed defenders, that ensemble-weight learning from budgeted labels is the most reliable defense, that similarity reranking helps modestly, and that the ensemble is outperformed by its own autoencoder. Gains against generated attacks transferred to real held-out anomalies on aPascal, CICIoMT2024 and Clearscope, had no clear effect on six other datasets, were mixed on CelebA-bald, and reversed on Covertype. Whether a Red Queen loop helps find real attacks is therefore an empirical question for each deployment, one this protocol is designed to answer.

\section*{Code and Data Availability}
The implementation, run configurations, per-round metrics, paired-effect tables, held-out splits, and the scripts that regenerate every table and figure will be released upon publication. An anonymized copy is available to reviewers on request.

\bibliographystyle{ieeetr}
\bibliography{refs}

\appendices
\section{Per-setting results of Study 1 and Study 2}\label{app:full}

\begin{figure*}
\centering
\includegraphics[width=\textwidth]{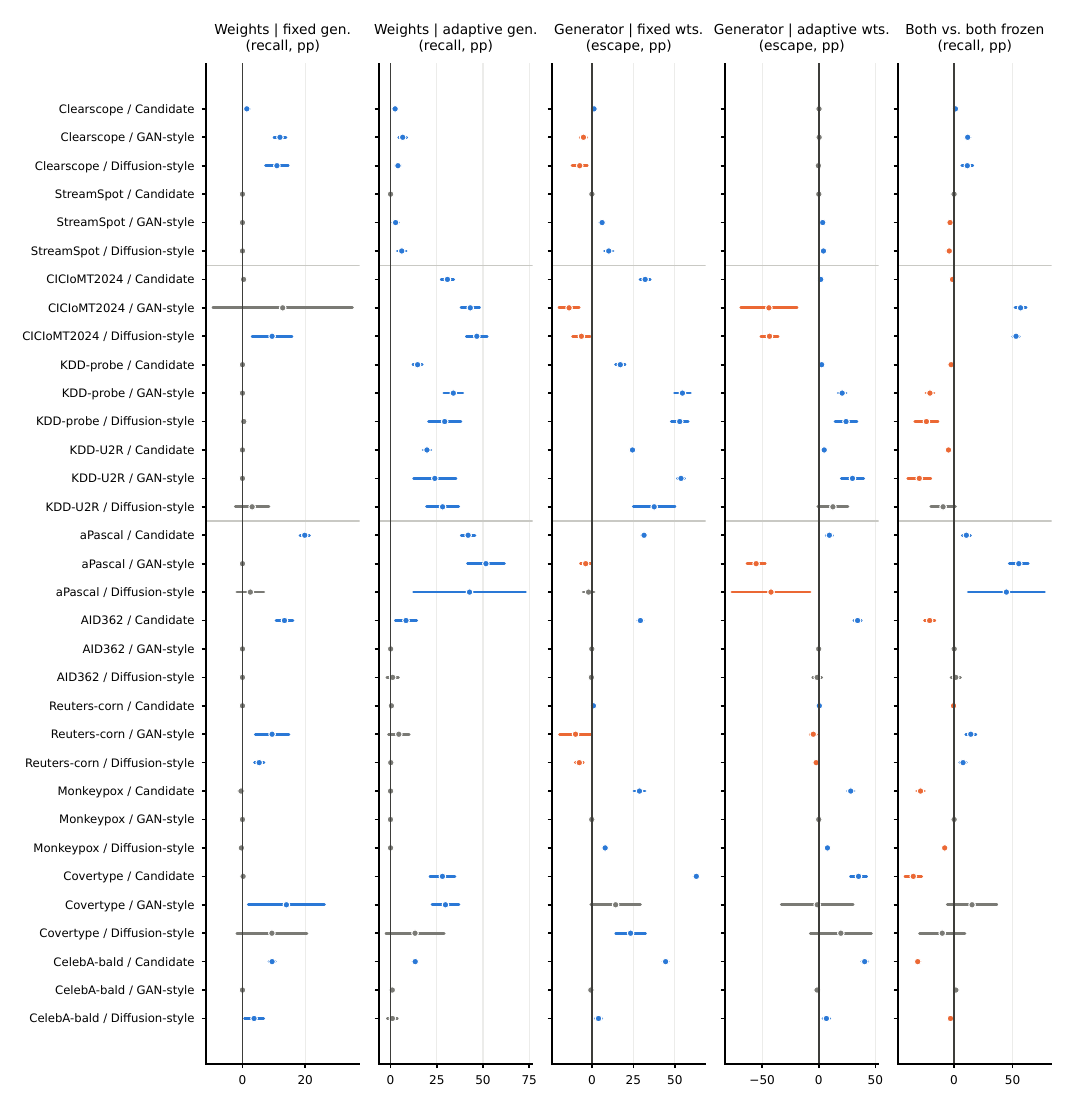}
\caption{Study~1 paired contrasts with 95\% intervals (percentage points, $n=5$ seeds, all rounds) for all 33 settings, grouped into provenance (top), network (middle) and tabular (bottom) datasets. Blue: interval above zero; orange: below zero; gray: includes zero. For the two generator panels, positive values mean that generator adaptation increased escape from inspection.}
\label{fig:forest}
\end{figure*}

\begin{figure*}
\centering
\includegraphics[width=\textwidth]{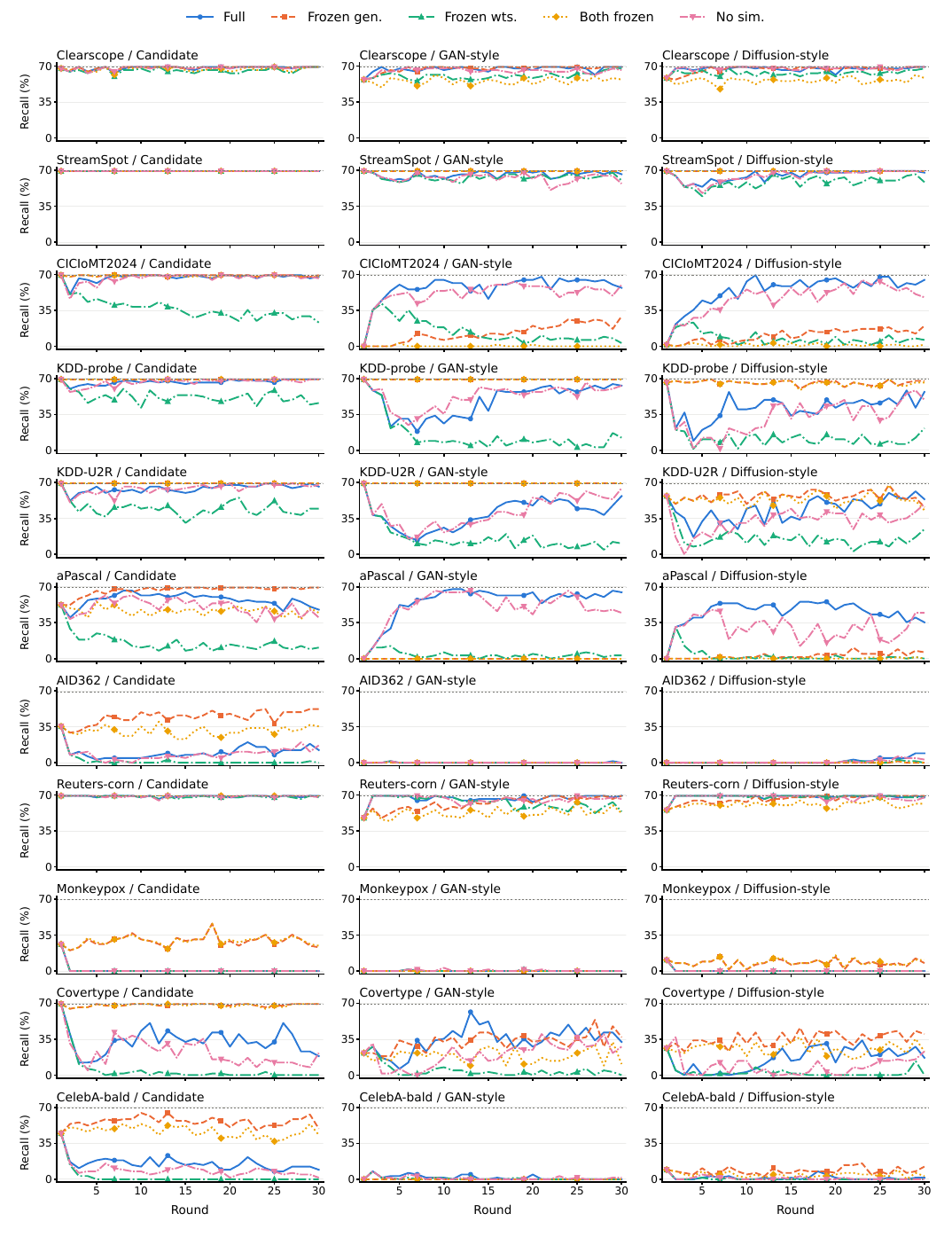}
\caption{Seed-mean inspection recall@9 per round for all 33 dataset/generator settings and five conditions. The dotted line is the $9/13$ ceiling. Curves show trends only; uncertainty is assessed with the paired contrasts in Tables~\ref{tab:primary}--\ref{tab:joint}.}
\label{fig:traj}
\end{figure*}

This appendix reports every dataset/generator setting: seed-mean inspection recall and mixed-feedback rounds by condition (Table~\ref{tab:means}), the Study~1 contrasts (Fig.~\ref{fig:forest}, Tables~\ref{tab:primary} and~\ref{tab:joint}), the unrealism proxy (Table~\ref{tab:unrealism}), the Study~2 effects (Table~\ref{tab:extfull}), and per-round trajectories (Fig.~\ref{fig:traj}). All values are regenerated from the released result files by \texttt{make\_tables\_figures.py}.

\begin{table*}\centering\caption{Seed-mean inspection recall@9 (\%) over all 30 rounds, and mean number of rounds (of 30) whose inspected set contained both a positive and a negative, the precondition for a weight update. The recall ceiling is $9/13=69.23\%$.}\label{tab:means}
\scriptsize\setlength{\tabcolsep}{3pt}\begin{tabular}{llrrrrr|rrrrr}\toprule
 & & \multicolumn{5}{c|}{Inspection recall@9 (\%)} & \multicolumn{5}{c}{Mixed-feedback rounds} \\
Dataset & Generator & Full & Frozen gen. & Frozen wts. & Both frozen & No sim. & Full & Frozen gen. & Frozen wts. & Both frozen & No sim. \\\midrule
\multirow{3}{*}{Clearscope} & Candidate & 68.31 & 68.51 & 65.85 & 67.13 & 68.21 & 3.4 & 2.6 & 11.2 & 7.6 & 3.6 \\
 & GAN-style & 67.13 & 67.44 & 60.56 & 55.49 & 65.33 & 6.8 & 5.4 & 21.4 & 26.6 & 11.8 \\
 & Diffusion-style & 67.28 & 66.92 & 63.28 & 55.95 & 67.85 & 6.4 & 7.0 & 17.2 & 26.2 & 4.6 \\
\multirow{3}{*}{StreamSpot} & Candidate & 69.23 & 69.23 & 69.23 & 69.23 & 69.23 & 0.0 & 0.0 & 0.0 & 0.0 & 0.0 \\
 & GAN-style & 65.79 & 69.23 & 63.08 & 69.23 & 62.77 & 9.8 & 0.0 & 17.4 & 0.0 & 17.6 \\
 & Diffusion-style & 65.13 & 69.23 & 59.08 & 69.23 & 64.82 & 10.2 & 0.0 & 22.8 & 0.0 & 10.4 \\
\midrule
\multirow{3}{*}{CICIoMT2024} & Candidate & 67.23 & 68.92 & 36.46 & 68.56 & 66.46 & 5.6 & 1.2 & 28.8 & 2.6 & 6.0 \\
 & GAN-style & 57.08 & 13.03 & 13.95 & 0.21 & 51.28 & 16.2 & 9.6 & 21.0 & 0.6 & 24.0 \\
 & Diffusion-style & 54.10 & 10.56 & 7.44 & 1.13 & 46.46 & 18.6 & 18.4 & 14.6 & 4.4 & 23.4 \\
\multirow{3}{*}{KDD-probe} & Candidate & 66.72 & 69.23 & 52.10 & 69.23 & 66.51 & 8.6 & 0.0 & 27.2 & 0.0 & 7.2 \\
 & GAN-style & 48.62 & 69.23 & 14.67 & 69.23 & 52.67 & 22.8 & 0.0 & 18.8 & 0.0 & 19.0 \\
 & Diffusion-style & 41.85 & 65.90 & 12.56 & 65.49 & 33.28 & 23.0 & 10.4 & 19.0 & 11.2 & 21.6 \\
\multirow{3}{*}{KDD-U2R} & Candidate & 64.46 & 69.23 & 44.77 & 69.23 & 64.31 & 11.6 & 0.0 & 29.0 & 0.0 & 11.0 \\
 & GAN-style & 39.49 & 69.23 & 15.54 & 69.23 & 42.00 & 25.4 & 0.0 & 23.6 & 0.0 & 25.2 \\
 & Diffusion-style & 44.26 & 56.72 & 16.10 & 53.64 & 32.82 & 21.8 & 20.0 & 21.6 & 22.2 & 22.4 \\
\midrule
\multirow{3}{*}{aPascal} & Candidate & 57.18 & 66.51 & 15.23 & 46.67 & 50.36 & 22.8 & 6.8 & 27.4 & 29.4 & 27.2 \\
 & GAN-style & 55.33 & 0.00 & 3.74 & 0.00 & 50.26 & 11.8 & 0.0 & 8.8 & 0.0 & 20.6 \\
 & Diffusion-style & 45.08 & 2.87 & 2.36 & 0.36 & 29.74 & 8.0 & 6.8 & 3.0 & 1.4 & 14.8 \\
\multirow{3}{*}{AID362} & Candidate & 10.21 & 44.46 & 1.85 & 31.08 & 8.82 & 19.8 & 29.0 & 3.2 & 29.8 & 19.6 \\
 & GAN-style & 0.10 & 0.00 & 0.05 & 0.00 & 0.05 & 0.4 & 0.0 & 0.2 & 0.0 & 0.2 \\
 & Diffusion-style & 1.49 & 0.05 & 0.36 & 0.05 & 0.92 & 2.0 & 0.2 & 1.2 & 0.2 & 1.8 \\
\multirow{3}{*}{Reuters-corn} & Candidate & 68.77 & 69.23 & 68.31 & 69.23 & 68.67 & 1.8 & 0.0 & 3.6 & 0.0 & 2.2 \\
 & GAN-style & 66.72 & 61.85 & 62.26 & 52.41 & 65.59 & 7.0 & 14.6 & 13.0 & 27.2 & 8.4 \\
 & Diffusion-style & 68.36 & 66.00 & 68.26 & 60.67 & 67.64 & 2.6 & 8.6 & 3.0 & 21.4 & 3.6 \\
\multirow{3}{*}{Monkeypox} & Candidate & 0.87 & 29.08 & 0.87 & 29.54 & 0.87 & 1.0 & 29.8 & 1.0 & 29.8 & 1.0 \\
 & GAN-style & 0.05 & 0.00 & 0.10 & 0.00 & 0.36 & 0.2 & 0.0 & 0.4 & 0.0 & 1.2 \\
 & Diffusion-style & 0.36 & 8.00 & 0.36 & 8.36 & 0.36 & 0.8 & 19.4 & 0.8 & 19.6 & 0.8 \\
\multirow{3}{*}{Covertype} & Candidate & 33.18 & 68.26 & 5.13 & 68.05 & 22.26 & 25.4 & 3.2 & 5.0 & 3.8 & 19.8 \\
 & GAN-style & 34.10 & 32.72 & 4.41 & 18.72 & 20.31 & 25.6 & 22.0 & 9.2 & 19.6 & 17.0 \\
 & Diffusion-style & 15.74 & 35.23 & 2.51 & 25.85 & 8.77 & 11.2 & 27.4 & 4.4 & 27.6 & 6.0 \\
\multirow{3}{*}{CelebA-bald} & Candidate & 15.49 & 56.00 & 2.15 & 46.56 & 9.03 & 27.0 & 25.8 & 2.8 & 29.4 & 19.2 \\
 & GAN-style & 1.54 & 0.00 & 0.62 & 0.00 & 0.97 & 4.2 & 0.0 & 1.8 & 0.0 & 2.8 \\
 & Diffusion-style & 1.38 & 8.10 & 0.41 & 4.41 & 0.92 & 3.2 & 19.0 & 1.0 & 13.4 & 2.2 \\
\bottomrule\end{tabular}\end{table*}

\begin{table*}\centering\caption{Paired seed-level contrasts, all 33 settings (percentage points, mean [95\% Student-$t$ interval], $n=5$ seeds, all 30 rounds). $W\mid G$: enabling weight learning given the generator condition (positive favours the defender). $G\mid W$: enabling generator adaptation given the weight condition, measured as inspection escape rate (positive favours the generator). $\uparrow$/$\downarrow$: interval above/below zero; $^{\dagger}$: identical runs.}\label{tab:primary}
\scriptsize\setlength{\tabcolsep}{2.6pt}\begin{tabular}{llcccc}\toprule
Dataset & Generator & $W\mid G_{\text{fixed}}$ (recall) & $W\mid G_{\text{adapt}}$ (recall) & $G\mid W_{\text{fixed}}$ (escape) & $G\mid W_{\text{adapt}}$ (escape) \\\midrule
\multirow{3}{*}{Clearscope} & Candidate & +1.4$^{\uparrow}$ [+0.6, +2.2] & +2.5$^{\uparrow}$ [+1.7, +3.2] & +1.3$^{\uparrow}$ [+0.8, +1.8] & +0.2 [-0.1, +0.6] \\
 & GAN-style & +11.9$^{\uparrow}$ [+10.0, +13.9] & +6.6$^{\uparrow}$ [+4.4, +8.7] & -5.1$^{\downarrow}$ [-7.1, -3.1] & +0.3 [-0.3, +1.0] \\
 & Diffusion-style & +11.0$^{\uparrow}$ [+7.3, +14.6] & +4.0$^{\uparrow}$ [+2.7, +5.3] & -7.3$^{\downarrow}$ [-11.9, -2.7] & -0.4 [-1.4, +0.7] \\
\multirow{3}{*}{StreamSpot} & Candidate & 0$^{\dagger}$ & 0$^{\dagger}$ & 0$^{\dagger}$ & 0$^{\dagger}$ \\
 & GAN-style & 0$^{\dagger}$ & +2.7$^{\uparrow}$ [+1.2, +4.3] & +6.2$^{\uparrow}$ [+4.7, +7.6] & +3.4$^{\uparrow}$ [+2.2, +4.7] \\
 & Diffusion-style & 0$^{\dagger}$ & +6.1$^{\uparrow}$ [+3.7, +8.5] & +10.2$^{\uparrow}$ [+7.6, +12.7] & +4.1$^{\uparrow}$ [+2.0, +6.2] \\
\midrule
\multirow{3}{*}{CICIoMT2024} & Candidate & +0.4 [-0.3, +1.0] & +30.8$^{\uparrow}$ [+27.4, +34.2] & +32.1$^{\uparrow}$ [+29.0, +35.2] & +1.7$^{\uparrow}$ [+1.3, +2.1] \\
 & GAN-style & +12.8 [-9.4, +35.1] & +43.1$^{\uparrow}$ [+38.1, +48.2] & -13.7$^{\downarrow}$ [-19.9, -7.6] & -44.1$^{\downarrow}$ [-69.0, -19.1] \\
 & Diffusion-style & +9.4$^{\uparrow}$ [+3.1, +15.8] & +46.7$^{\uparrow}$ [+41.0, +52.3] & -6.3$^{\downarrow}$ [-11.6, -1.0] & -43.5$^{\downarrow}$ [-51.2, -35.9] \\
\multirow{3}{*}{KDD-probe} & Candidate & 0$^{\dagger}$ & +14.6$^{\uparrow}$ [+12.1, +17.1] & +17.1$^{\uparrow}$ [+14.3, +20.0] & +2.5$^{\uparrow}$ [+1.8, +3.2] \\
 & GAN-style & 0$^{\dagger}$ & +33.9$^{\uparrow}$ [+28.8, +39.1] & +54.6$^{\uparrow}$ [+49.8, +59.4] & +20.6$^{\uparrow}$ [+17.2, +24.1] \\
 & Diffusion-style & +0.4 [-0.1, +0.9] & +29.3$^{\uparrow}$ [+20.5, +38.0] & +52.9$^{\uparrow}$ [+47.8, +58.0] & +24.1$^{\uparrow}$ [+14.3, +33.8] \\
\multirow{3}{*}{KDD-U2R} & Candidate & 0$^{\dagger}$ & +19.7$^{\uparrow}$ [+17.6, +21.8] & +24.5$^{\uparrow}$ [+23.1, +25.8] & +4.8$^{\uparrow}$ [+3.3, +6.2] \\
 & GAN-style & 0$^{\dagger}$ & +23.9$^{\uparrow}$ [+12.5, +35.4] & +53.7$^{\uparrow}$ [+51.5, +55.8] & +29.7$^{\uparrow}$ [+19.9, +39.6] \\
 & Diffusion-style & +3.1 [-2.3, +8.4] & +28.2$^{\uparrow}$ [+19.5, +36.8] & +37.5$^{\uparrow}$ [+25.0, +50.1] & +12.5 [-0.9, +25.8] \\
\midrule
\multirow{3}{*}{aPascal} & Candidate & +19.8$^{\uparrow}$ [+18.3, +21.3] & +41.9$^{\uparrow}$ [+38.2, +45.7] & +31.4$^{\uparrow}$ [+30.1, +32.8] & +9.3$^{\uparrow}$ [+6.5, +12.2] \\
 & GAN-style & 0$^{\dagger}$ & +51.6$^{\uparrow}$ [+41.6, +61.6] & -3.7$^{\downarrow}$ [-6.9, -0.6] & -55.3$^{\downarrow}$ [-63.4, -47.2] \\
 & Diffusion-style & +2.5 [-1.8, +6.8] & +42.7$^{\uparrow}$ [+12.4, +73.0] & -2.0 [-5.3, +1.3] & -42.2$^{\downarrow}$ [-76.8, -7.7] \\
\multirow{3}{*}{AID362} & Candidate & +13.4$^{\uparrow}$ [+10.7, +16.1] & +8.4$^{\uparrow}$ [+2.6, +14.1] & +29.2$^{\uparrow}$ [+27.6, +30.9] & +34.3$^{\uparrow}$ [+31.0, +37.6] \\
 & GAN-style & 0$^{\dagger}$ & +0.1 [-0.1, +0.2] & -0.1 [-0.2, +0.1] & -0.1 [-0.4, +0.2] \\
 & Diffusion-style & 0$^{\dagger}$ & +1.1 [-2.0, +4.3] & -0.3 [-1.2, +0.5] & -1.4 [-5.4, +2.6] \\
\multirow{3}{*}{Reuters-corn} & Candidate & 0$^{\dagger}$ & +0.5 [0.0, +0.9] & +0.9$^{\uparrow}$ [+0.2, +1.6] & +0.5$^{\uparrow}$ [+0.2, +0.7] \\
 & GAN-style & +9.4$^{\uparrow}$ [+4.1, +14.8] & +4.5 [-1.2, +10.1] & -9.8$^{\downarrow}$ [-19.5, -0.2] & -4.9$^{\downarrow}$ [-7.6, -2.1] \\
 & Diffusion-style & +5.3$^{\uparrow}$ [+3.8, +6.9] & +0.1 [-0.6, +0.8] & -7.6$^{\downarrow}$ [-10.0, -5.1] & -2.4$^{\downarrow}$ [-3.8, -0.9] \\
\multirow{3}{*}{Monkeypox} & Candidate & -0.5 [-1.3, +0.4] & 0$^{\dagger}$ & +28.7$^{\uparrow}$ [+25.3, +32.0] & +28.2$^{\uparrow}$ [+25.2, +31.2] \\
 & GAN-style & 0$^{\dagger}$ & -0.1 [-0.2, +0.1] & -0.1 [-0.4, +0.2] & -0.1 [-0.2, +0.1] \\
 & Diffusion-style & -0.4 [-0.9, +0.2] & 0$^{\dagger}$ & +8.0$^{\uparrow}$ [+6.9, +9.1] & +7.6$^{\uparrow}$ [+6.2, +9.1] \\
\multirow{3}{*}{Covertype} & Candidate & +0.2 [-0.3, +0.7] & +28.1$^{\uparrow}$ [+21.3, +34.8] & +62.9$^{\uparrow}$ [+61.6, +64.2] & +35.1$^{\uparrow}$ [+27.9, +42.2] \\
 & GAN-style & +14.0$^{\uparrow}$ [+1.9, +26.1] & +29.7$^{\uparrow}$ [+22.4, +37.0] & +14.3 [-0.6, +29.3] & -1.4 [-33.1, +30.3] \\
 & Diffusion-style & +9.4 [-1.8, +20.6] & +13.2 [-2.5, +29.0] & +23.3$^{\uparrow}$ [+14.3, +32.4] & +19.5 [-7.6, +46.5] \\
\multirow{3}{*}{CelebA-bald} & Candidate & +9.4$^{\uparrow}$ [+8.4, +10.4] & +13.3$^{\uparrow}$ [+12.1, +14.6] & +44.4$^{\uparrow}$ [+42.8, +46.0] & +40.5$^{\uparrow}$ [+37.9, +43.2] \\
 & GAN-style & 0$^{\dagger}$ & +0.9 [-0.1, +1.9] & -0.6 [-1.4, +0.2] & -1.5 [-3.3, +0.2] \\
 & Diffusion-style & +3.7$^{\uparrow}$ [+0.6, +6.8] & +1.0 [-1.7, +3.7] & +4.0$^{\uparrow}$ [+2.1, +5.9] & +6.7$^{\uparrow}$ [+3.8, +9.7] \\
\midrule
\multicolumn{2}{l}{Intervals $>0$ / $<0$ / incl.\ 0} & 11 / 0 / 22 & 21 / 0 / 12 & 19 / 7 / 7 & 16 / 6 / 11 \\
\bottomrule\end{tabular}\end{table*}

\begin{table*}\centering\caption{Joint, interaction, and similarity contrasts, all 33 settings (same conventions as Table~\ref{tab:primary}). Interaction is full $-$ frozen generator $-$ frozen weights $+$ both frozen.}\label{tab:joint}
\scriptsize\setlength{\tabcolsep}{2.6pt}\begin{tabular}{llcccc}\toprule
Dataset & Generator & Both vs.\ frozen (recall) & Interaction (recall) & Similarity (nDCG$\times$100) & Similarity (recall) \\\midrule
\multirow{3}{*}{Clearscope} & Candidate & +1.2$^{\uparrow}$ [+0.4, +1.9] & +1.1$^{\uparrow}$ [+0.4, +1.7] & +0.4$^{\uparrow}$ [+0.1, +0.6] & +0.1 [-0.1, +0.3] \\
 & GAN-style & +11.6$^{\uparrow}$ [+9.6, +13.7] & -5.4$^{\downarrow}$ [-7.7, -3.1] & +3.3$^{\uparrow}$ [+1.9, +4.6] & +1.8$^{\uparrow}$ [+0.8, +2.8] \\
 & Diffusion-style & +11.3$^{\uparrow}$ [+6.6, +16.0] & -7.0$^{\downarrow}$ [-10.6, -3.3] & +1.4$^{\uparrow}$ [+0.7, +2.0] & -0.6 [-1.4, +0.2] \\
\multirow{3}{*}{StreamSpot} & Candidate & 0$^{\dagger}$ & 0$^{\dagger}$ & 0$^{\dagger}$ & 0$^{\dagger}$ \\
 & GAN-style & -3.4$^{\downarrow}$ [-4.7, -2.2] & +2.7$^{\uparrow}$ [+1.2, +4.3] & +4.2$^{\uparrow}$ [+1.1, +7.2] & +3.0$^{\uparrow}$ [+0.1, +5.9] \\
 & Diffusion-style & -4.1$^{\downarrow}$ [-6.2, -2.0] & +6.1$^{\uparrow}$ [+3.7, +8.5] & +2.5$^{\uparrow}$ [+1.1, +4.0] & +0.3 [-1.6, +2.2] \\
\midrule
\multirow{3}{*}{CICIoMT2024} & Candidate & -1.3$^{\downarrow}$ [-2.1, -0.6] & +30.4$^{\uparrow}$ [+27.5, +33.3] & +1.9$^{\uparrow}$ [+1.1, +2.7] & +0.8$^{\uparrow}$ [+0.2, +1.3] \\
 & GAN-style & +56.9$^{\uparrow}$ [+52.1, +61.6] & +30.3$^{\uparrow}$ [+8.7, +51.9] & +11.3$^{\uparrow}$ [+4.8, +17.8] & +5.8 [-1.6, +13.2] \\
 & Diffusion-style & +53.0$^{\uparrow}$ [+50.1, +55.8] & +37.2$^{\uparrow}$ [+28.0, +46.5] & +16.3$^{\uparrow}$ [+10.0, +22.7] & +7.6$^{\uparrow}$ [+3.3, +12.0] \\
\multirow{3}{*}{KDD-probe} & Candidate & -2.5$^{\downarrow}$ [-3.2, -1.8] & +14.6$^{\uparrow}$ [+12.1, +17.1] & +1.1$^{\uparrow}$ [+0.1, +2.1] & +0.2 [-0.7, +1.1] \\
 & GAN-style & -20.6$^{\downarrow}$ [-24.1, -17.2] & +33.9$^{\uparrow}$ [+28.8, +39.1] & -3.5 [-10.7, +3.8] & -4.1 [-10.7, +2.6] \\
 & Diffusion-style & -23.6$^{\downarrow}$ [-33.6, -13.7] & +28.9$^{\uparrow}$ [+20.1, +37.6] & +16.6$^{\uparrow}$ [+1.6, +31.6] & +8.6 [-1.3, +18.4] \\
\multirow{3}{*}{KDD-U2R} & Candidate & -4.8$^{\downarrow}$ [-6.2, -3.3] & +19.7$^{\uparrow}$ [+17.6, +21.8] & +1.3 [-0.6, +3.2] & +0.2 [-2.0, +2.3] \\
 & GAN-style & -29.7$^{\downarrow}$ [-39.6, -19.9] & +23.9$^{\uparrow}$ [+12.5, +35.4] & -0.4 [-8.2, +7.3] & -2.5 [-10.0, +5.0] \\
 & Diffusion-style & -9.4 [-19.9, +1.2] & +25.1$^{\uparrow}$ [+11.5, +38.7] & +19.1 [-4.1, +42.3] & +11.4 [-7.7, +30.6] \\
\midrule
\multirow{3}{*}{aPascal} & Candidate & +10.5$^{\uparrow}$ [+7.0, +14.0] & +22.1$^{\uparrow}$ [+19.4, +24.8] & +10.7$^{\uparrow}$ [+8.7, +12.8] & +6.8$^{\uparrow}$ [+4.5, +9.1] \\
 & GAN-style & +55.3$^{\uparrow}$ [+47.2, +63.4] & +51.6$^{\uparrow}$ [+41.6, +61.6] & +9.0 [-0.8, +18.8] & +5.1 [-5.0, +15.1] \\
 & Diffusion-style & +44.7$^{\uparrow}$ [+12.1, +77.3] & +40.2$^{\uparrow}$ [+8.0, +72.4] & +25.2 [-2.0, +52.4] & +15.3 [-2.3, +32.9] \\
\multirow{3}{*}{AID362} & Candidate & -20.9$^{\downarrow}$ [-25.3, -16.4] & -5.0$^{\downarrow}$ [-9.7, -0.4] & +12.9$^{\uparrow}$ [+4.8, +20.9] & +1.4 [-1.9, +4.7] \\
 & GAN-style & +0.1 [-0.2, +0.4] & +0.1 [-0.1, +0.2] & +0.4 [-0.7, +1.4] & +0.1 [-0.1, +0.2] \\
 & Diffusion-style & +1.4 [-2.6, +5.4] & +1.1 [-2.0, +4.3] & +2.5 [-4.4, +9.4] & +0.6 [-1.0, +2.1] \\
\multirow{3}{*}{Reuters-corn} & Candidate & -0.5$^{\downarrow}$ [-0.7, -0.2] & +0.5 [0.0, +0.9] & +0.4 [-0.1, +0.9] & +0.1 [-0.3, +0.5] \\
 & GAN-style & +14.3$^{\uparrow}$ [+10.0, +18.7] & -5.0 [-15.7, +5.7] & +4.5$^{\uparrow}$ [+0.4, +8.6] & +1.1 [-1.3, +3.6] \\
 & Diffusion-style & +7.7$^{\uparrow}$ [+4.9, +10.5] & -5.2$^{\downarrow}$ [-6.7, -3.8] & +2.6$^{\uparrow}$ [+0.1, +5.1] & +0.7 [-0.3, +1.7] \\
\multirow{3}{*}{Monkeypox} & Candidate & -28.7$^{\downarrow}$ [-32.0, -25.3] & +0.5 [-0.4, +1.3] & +0.2 [-0.1, +0.4] & 0$^{\dagger}$ \\
 & GAN-style & +0.1 [-0.1, +0.2] & -0.1 [-0.2, +0.1] & -0.9 [-3.3, +1.6] & -0.3 [-1.2, +0.5] \\
 & Diffusion-style & -8.0$^{\downarrow}$ [-9.1, -6.9] & +0.4 [-0.2, +0.9] & +0.1 [-0.1, +0.2] & 0$^{\dagger}$ \\
\multirow{3}{*}{Covertype} & Candidate & -34.9$^{\downarrow}$ [-42.0, -27.7] & +27.8$^{\uparrow}$ [+21.1, +34.6] & +21.5$^{\uparrow}$ [+9.8, +33.2] & +10.9$^{\uparrow}$ [+4.7, +17.2] \\
 & GAN-style & +15.4 [-5.8, +36.6] & +15.7 [-1.6, +33.0] & +27.3$^{\uparrow}$ [+3.4, +51.3] & +13.8 [-0.4, +28.0] \\
 & Diffusion-style & -10.1 [-29.5, +9.3] & +3.8 [-16.8, +24.5] & +14.7 [-24.5, +53.9] & +7.0 [-15.3, +29.2] \\
\multirow{3}{*}{CelebA-bald} & Candidate & -31.1$^{\downarrow}$ [-33.0, -29.2] & +3.9$^{\uparrow}$ [+1.7, +6.1] & +16.9$^{\uparrow}$ [+12.7, +21.1] & +6.5$^{\uparrow}$ [+4.0, +9.0] \\
 & GAN-style & +1.5 [-0.2, +3.3] & +0.9 [-0.1, +1.9] & +2.4 [0.0, +4.8] & +0.6 [-0.1, +1.3] \\
 & Diffusion-style & -3.0$^{\downarrow}$ [-4.8, -1.3] & -2.7$^{\downarrow}$ [-4.0, -1.4] & +1.6 [-2.0, +5.1] & +0.5 [-0.8, +1.7] \\
\midrule
\multicolumn{2}{l}{Intervals $>0$ / $<0$ / incl.\ 0} & 10 / 15 / 8 & 17 / 5 / 11 & 17 / 0 / 16 & 7 / 0 / 26 \\
\bottomrule\end{tabular}\end{table*}

\begin{table}\centering\caption{Statistical unrealism proxy ($\times10^{3}$). Init.: both frozen; Adapt: frozen weights; Full: both updates. Last column: paired frozen-weights $-$ both-frozen contrast (effect of generator adaptation).}\label{tab:unrealism}
\scriptsize\setlength{\tabcolsep}{2pt}\begin{tabular}{llrrrc}\toprule
Data & Gen. & Init. & Adapt & Full & Adaptation effect \\\midrule
\multirow{3}{*}{Clearscope} & Candidate & 21.0 & 17.1 & 17.0 & -3.94$^{\downarrow}$ [-4.20, -3.68] \\
 & GAN-style & 14.8 & 23.7 & 22.0 & +8.98$^{\uparrow}$ [+6.16, +11.81] \\
 & Diffusion-style & 15.0 & 42.2 & 41.2 & +27.25$^{\uparrow}$ [+21.77, +32.73] \\
\multirow{3}{*}{StreamSpot} & Candidate & 88.4 & 37.2 & 37.2 & -51.17$^{\downarrow}$ [-52.73, -49.61] \\
 & GAN-style & 5.7 & 132.9 & 130.1 & +127.16$^{\uparrow}$ [+118.29, +136.03] \\
 & Diffusion-style & 1.5 & 192.1 & 175.1 & +190.64$^{\uparrow}$ [+172.28, +209.00] \\
\midrule
\multirow{3}{*}{CICIoMT2024} & Candidate & 44.6 & 34.7 & 34.4 & -9.89$^{\downarrow}$ [-11.65, -8.14] \\
 & GAN-style & 18.0 & 73.5 & 62.2 & +55.49$^{\uparrow}$ [+46.55, +64.42] \\
 & Diffusion-style & 6.8 & 83.2 & 80.2 & +76.36$^{\uparrow}$ [+65.20, +87.51] \\
\multirow{3}{*}{KDD-probe} & Candidate & 11.2 & 11.1 & 7.1 & -0.15 [-0.77, +0.47] \\
 & GAN-style & 9.1 & 19.2 & 15.4 & +10.07$^{\uparrow}$ [+9.28, +10.86] \\
 & Diffusion-style & 2.2 & 23.5 & 18.4 & +21.26$^{\uparrow}$ [+20.15, +22.38] \\
\multirow{3}{*}{KDD-U2R} & Candidate & 17.3 & 12.6 & 9.3 & -4.72$^{\downarrow}$ [-5.31, -4.13] \\
 & GAN-style & 6.7 & 18.1 & 16.6 & +11.42$^{\uparrow}$ [+10.43, +12.41] \\
 & Diffusion-style & 1.8 & 20.3 & 17.8 & +18.47$^{\uparrow}$ [+17.61, +19.32] \\
\midrule
\multirow{3}{*}{aPascal} & Candidate & 24.4 & 23.3 & 21.8 & -1.10 [-2.72, +0.51] \\
 & GAN-style & 8.3 & 45.1 & 49.8 & +36.81$^{\uparrow}$ [+25.85, +47.76] \\
 & Diffusion-style & 3.0 & 59.4 & 56.8 & +56.43$^{\uparrow}$ [+47.36, +65.50] \\
\multirow{3}{*}{AID362} & Candidate & 12.5 & 6.8 & 7.1 & -5.63$^{\downarrow}$ [-6.22, -5.04] \\
 & GAN-style & 26.7 & 16.3 & 16.2 & -10.44$^{\downarrow}$ [-11.69, -9.19] \\
 & Diffusion-style & 7.8 & 17.4 & 17.5 & +9.59$^{\uparrow}$ [+8.50, +10.69] \\
\multirow{3}{*}{Reuters-corn} & Candidate & 11.5 & 11.1 & 11.0 & -0.42 [-1.55, +0.70] \\
 & GAN-style & 31.3 & 41.1 & 42.0 & +9.87$^{\uparrow}$ [+5.18, +14.56] \\
 & Diffusion-style & 10.3 & 67.7 & 66.5 & +57.38$^{\uparrow}$ [+47.67, +67.08] \\
\multirow{3}{*}{Monkeypox} & Candidate & 22.4 & 125.8 & 124.2 & +103.35$^{\uparrow}$ [+97.95, +108.74] \\
 & GAN-style & 89.9 & 69.8 & 70.3 & -20.11$^{\downarrow}$ [-29.25, -10.97] \\
 & Diffusion-style & 22.4 & 66.3 & 68.8 & +43.94$^{\uparrow}$ [+38.04, +49.85] \\
\multirow{3}{*}{Covertype} & Candidate & 17.1 & 23.7 & 23.9 & +6.63$^{\uparrow}$ [+4.30, +8.95] \\
 & GAN-style & 10.4 & 50.3 & 27.6 & +39.88$^{\uparrow}$ [+34.07, +45.69] \\
 & Diffusion-style & 3.1 & 62.8 & 53.4 & +59.69$^{\uparrow}$ [+53.97, +65.42] \\
\multirow{3}{*}{CelebA-bald} & Candidate & 25.9 & 31.1 & 25.2 & +5.11$^{\uparrow}$ [+3.64, +6.57] \\
 & GAN-style & 58.3 & 62.0 & 56.0 & +3.60 [-7.49, +14.70] \\
 & Diffusion-style & 9.2 & 76.3 & 74.1 & +67.11$^{\uparrow}$ [+52.24, +81.97] \\
\bottomrule\end{tabular}\end{table}

\begin{table*}\centering\caption{Study~2, per setting: condition $-$ full on inspection recall (pp, all rounds, $n=5$ seeds). $\uparrow$/$\downarrow$: interval above/below zero; $^{\dagger}$: identical runs (the candidate sampler does not use $\lambda_{\text{real}}$).}\label{tab:extfull}
\scriptsize\setlength{\tabcolsep}{3pt}\begin{tabular}{llccccccc}\toprule
Dataset & Generator & AE only & IF only & RID only & GAE only & Medoid compressor & Mask compressor & No plausibility \\\midrule
\multirow{3}{*}{Clearscope} & Candidate & +0.9$^{\uparrow}$ & -41.8$^{\downarrow}$ & -1.3$^{\downarrow}$ & -68.3$^{\downarrow}$ & -0.1 & -0.2$^{\downarrow}$ & 0$^{\dagger}$ \\
 & GAN-style & +1.1 & -57.2$^{\downarrow}$ & -17.5$^{\downarrow}$ & -67.1$^{\downarrow}$ & +0.0 & +0.1 & -0.1 \\
 & Diffusion-style & +1.0$^{\uparrow}$ & -64.7$^{\downarrow}$ & -6.3$^{\downarrow}$ & -67.3$^{\downarrow}$ & +0.4 & +0.4 & +0.6 \\
\multirow{3}{*}{StreamSpot} & Candidate & 0$^{\dagger}$ & -16.4$^{\downarrow}$ & -8.6$^{\downarrow}$ & -69.2$^{\downarrow}$ & 0$^{\dagger}$ & 0$^{\dagger}$ & 0$^{\dagger}$ \\
 & GAN-style & -9.6$^{\downarrow}$ & -21.3$^{\downarrow}$ & -33.3$^{\downarrow}$ & -65.8$^{\downarrow}$ & -0.7 & -0.8 & +1.4$^{\uparrow}$ \\
 & Diffusion-style & -22.9$^{\downarrow}$ & -29.9$^{\downarrow}$ & -51.7$^{\downarrow}$ & -65.1$^{\downarrow}$ & -0.7 & -2.1$^{\downarrow}$ & +1.0 \\
\midrule
\multirow{3}{*}{CICIoMT2024} & Candidate & +1.9$^{\uparrow}$ & -65.6$^{\downarrow}$ & -66.7$^{\downarrow}$ & -67.2$^{\downarrow}$ & -0.7$^{\downarrow}$ & -0.7$^{\downarrow}$ & 0$^{\dagger}$ \\
 & GAN-style & +9.3$^{\uparrow}$ & -56.8$^{\downarrow}$ & -56.7$^{\downarrow}$ & -57.1$^{\downarrow}$ & +0.4 & -1.0 & +3.2$^{\uparrow}$ \\
 & Diffusion-style & +9.7$^{\uparrow}$ & -54.1$^{\downarrow}$ & -54.1$^{\downarrow}$ & -54.1$^{\downarrow}$ & +1.1 & +1.7 & +2.1$^{\uparrow}$ \\
\multirow{3}{*}{KDD-probe} & Candidate & +2.2$^{\uparrow}$ & -61.4$^{\downarrow}$ & -25.7$^{\downarrow}$ & -66.5$^{\downarrow}$ & -1.3$^{\downarrow}$ & -0.7 & 0$^{\dagger}$ \\
 & GAN-style & +20.5$^{\uparrow}$ & -43.8$^{\downarrow}$ & -30.1$^{\downarrow}$ & -47.6$^{\downarrow}$ & -0.6 & -0.5 & -1.9 \\
 & Diffusion-style & +25.4$^{\uparrow}$ & -39.3$^{\downarrow}$ & -35.0$^{\downarrow}$ & -41.3$^{\downarrow}$ & +5.1 & +2.9 & +5.6 \\
\multirow{3}{*}{KDD-U2R} & Candidate & +4.2$^{\uparrow}$ & -59.4$^{\downarrow}$ & -27.5$^{\downarrow}$ & -64.3$^{\downarrow}$ & -1.3$^{\downarrow}$ & -0.2 & 0$^{\dagger}$ \\
 & GAN-style & +28.6$^{\uparrow}$ & -35.4$^{\downarrow}$ & -27.1$^{\downarrow}$ & -38.9$^{\downarrow}$ & +1.2 & -0.1 & +6.2 \\
 & Diffusion-style & +23.0$^{\uparrow}$ & -41.3$^{\downarrow}$ & -38.5$^{\downarrow}$ & -43.9$^{\downarrow}$ & +1.9 & -0.2 & +2.7 \\
\midrule
\multirow{3}{*}{aPascal} & Candidate & -1.6 & -57.2$^{\downarrow}$ & -56.9$^{\downarrow}$ & -56.4$^{\downarrow}$ & -2.5$^{\downarrow}$ & -1.7 & 0$^{\dagger}$ \\
 & GAN-style & -12.9 & -55.3$^{\downarrow}$ & -55.3$^{\downarrow}$ & -53.9$^{\downarrow}$ & +2.3 & +1.9 & -2.8 \\
 & Diffusion-style & +7.6 & -45.1$^{\downarrow}$ & -45.1$^{\downarrow}$ & -44.7$^{\downarrow}$ & +1.6 & -3.9 & +13.6 \\
\multirow{3}{*}{AID362} & Candidate & +12.3$^{\uparrow}$ & -10.2$^{\downarrow}$ & -8.5$^{\downarrow}$ & -10.2$^{\downarrow}$ & -2.4 & +0.9 & 0$^{\dagger}$ \\
 & GAN-style & +1.5$^{\uparrow}$ & -0.1 & +1.2 & -0.1 & -0.1 & -0.1 & -0.1 \\
 & Diffusion-style & +0.6 & -1.5 & -1.0 & -1.5 & +0.1 & -0.6 & -1.5 \\
\multirow{3}{*}{Reuters-corn} & Candidate & -0.9 & -59.6$^{\downarrow}$ & -43.5$^{\downarrow}$ & -67.2$^{\downarrow}$ & +0.0 & -0.2 & 0$^{\dagger}$ \\
 & GAN-style & -12.0$^{\downarrow}$ & -63.3$^{\downarrow}$ & -54.7$^{\downarrow}$ & -66.1$^{\downarrow}$ & -0.2 & +0.3 & +0.6 \\
 & Diffusion-style & -0.9 & -65.7$^{\downarrow}$ & -44.2$^{\downarrow}$ & -68.0$^{\downarrow}$ & +0.3$^{\uparrow}$ & +0.1 & +0.2 \\
\multirow{3}{*}{Monkeypox} & Candidate & +1.3$^{\uparrow}$ & -0.7$^{\downarrow}$ & -0.8$^{\downarrow}$ & -0.6 & 0$^{\dagger}$ & 0$^{\dagger}$ & 0$^{\dagger}$ \\
 & GAN-style & +3.3$^{\uparrow}$ & +0.1 & +0.5 & +0.4 & 0$^{\dagger}$ & -0.1 & -0.1 \\
 & Diffusion-style & +2.7$^{\uparrow}$ & -0.2 & -0.4 & +0.6 & 0$^{\dagger}$ & 0$^{\dagger}$ & 0$^{\dagger}$ \\
\multirow{3}{*}{Covertype} & Candidate & -5.1 & -31.8$^{\downarrow}$ & -30.6$^{\downarrow}$ & -31.5$^{\downarrow}$ & -4.1 & +0.9 & 0$^{\dagger}$ \\
 & GAN-style & +17.9$^{\uparrow}$ & -32.5$^{\downarrow}$ & -33.0$^{\downarrow}$ & -33.5$^{\downarrow}$ & -0.6 & -0.6 & -4.1 \\
 & Diffusion-style & +37.7$^{\uparrow}$ & -14.6 & -15.1 & -15.0 & -0.9 & -0.3 & +10.3 \\
\multirow{3}{*}{CelebA-bald} & Candidate & +1.0 & -15.1$^{\downarrow}$ & -15.3$^{\downarrow}$ & -15.5$^{\downarrow}$ & -2.0$^{\downarrow}$ & -1.5$^{\downarrow}$ & 0$^{\dagger}$ \\
 & GAN-style & +5.1$^{\uparrow}$ & -1.5 & -1.5 & -1.4 & +0.5 & +0.8 & -0.4 \\
 & Diffusion-style & +5.3$^{\uparrow}$ & -1.4 & -1.0 & -1.2 & +0.5 & +0.1 & +0.4 \\
\bottomrule\end{tabular}\end{table*}

\end{document}